\documentclass[letterpaper]{article} 
\usepackage{aaai2027} 
\usepackage[hyphens]{url} 
\usepackage{graphicx} 
\usepackage{natbib} 
\usepackage{caption} 
\usepackage{microtype}
\usepackage{subcaption}
\usepackage{booktabs}
\usepackage{pifont}

\usepackage{amsmath}
\usepackage{amssymb}
\usepackage{algorithmic}
\usepackage{multirow}
\usepackage[table]{xcolor}
\usepackage{placeins}
\newcommand{\tabnum}[1]{$#1$}
\newcommand{\tabnumB}[1]{$\boldsymbol{#1}$}
\newcommand{\tabnumU}[1]{$\underline{#1}$}
\newcommand{\methodname}{LEO-Gaussian}
\newcommand{\method}{\textsc{\methodname}}

\newcommand{\appendixref}[1]{\textup{#1}}
\newcommand{\appMethodDetails}{\appendixref{\ref{app:method_details}}}
\newcommand{\appTemporalMetrics}{\appendixref{\ref{app:temporal_metrics}}}
\newcommand{\appTheory}{\appendixref{\ref{app:theory}}}
\newcommand{\appDiagnostics}{\appendixref{\ref{app:experimental_protocols}}}
\newcommand{\appExtraExperiments}{\appendixref{\ref{app:extra_experiments}}}
\newcommand{\appQualitativeDIR}{\appendixref{\ref{app:qualitative_dir}}}

\newcommand{\mainEqApply}{\ref{eq:apply}}
\newcommand{\mainEqLBS}{\ref{eq:lbs}}
\newcommand{\mainEqMuA}{\ref{eq:muA}}
\newcommand{\mainEqSplit}{\ref{eq:split}}
\newcommand{\mainTheoremSmallSV}{\ref{thm:smallsv-main}}
\newcommand{\mainTableCrossDataset}{\ref{tab:4dlung_spare_main}}
\newcommand{\mainTableValidation}{\ref{tab:add_validation}}

\usepackage{mathtools}
\usepackage{amsthm}
\usepackage{algorithm}

\theoremstyle{plain}
\newtheorem{theorem}{Theorem}
\newtheorem{proposition}[theorem]{Proposition}
\newtheorem{lemma}[theorem]{Lemma}
\newtheorem{corollary}[theorem]{Corollary}
\theoremstyle{definition}

\newtheorem{assumption}[theorem]{Assumption}
\theoremstyle{remark}

\title{LEO-Gaussian: Structure-First Lagrangian--Eulerian Radiative Gaussian Splatting for Continuous-Time Tomographic Reconstruction}

\author{
    Kaiyu Guo\textsuperscript{\rm 1,2},
    Liang Zhao\textsuperscript{\rm 3},
    Biao Wang\textsuperscript{\rm 1},
    Kang Li\textsuperscript{\rm 1,4}\corresponding
}
\affiliations{
    \textsuperscript{\rm 1}West China Biomedical Big Data Center, West China Hospital, Sichuan University, Chengdu, China\\
    \textsuperscript{\rm 2}The Hong Kong University of Science and Technology (Guangzhou), Guangzhou, China\\
    \textsuperscript{\rm 3}Dyania Health, Jersey City, USA\\
    \textsuperscript{\rm 4}Med-X Center for Informatics, Sichuan University, Chengdu, China\\
    guokaiyu@scu.edu.cn, liangzhao1988@gmail.com, wangbiao@wchscu.cn, likang@wchscu.cn
}

\begin{document}

\maketitle

\begin{abstract}
Dynamic tomographic reconstruction from sparse projections is highly ill-posed: expressive deformation fields can match measurements while drifting anatomically over time.
We propose \method{}, a structure-first Lagrangian--Eulerian radiative Gaussian model that allocates center correction and localized covariance residuals through channel-wise splitting.
For sparse projection inversion, we assign distinct roles to existing anchors and factorized fields: center corrections are weighted toward a low-rank anchor scaffold, while a dense Eulerian field retains complementary log-scale strain and conservative rotation updates.
Controlled experiments attribute accuracy primarily to this weighting and anchors primarily to coherent optimization and efficiency. A local Jacobian analysis motivates suppressing redundant transport and stiff rotation.
Across public 4D CT benchmarks, \method\ improves fidelity, temporal coherence, and runtime over strong neural-field and radiative-Gaussian baselines.
Held-out-view, multi-case HFEN/TRE/ROI, noise/jitter, initialization, and real biplane studies further demonstrate local anatomical fidelity, robustness, and reliable unseen-view prediction under clinically practical acquisition constraints.
\end{abstract}

\begin{links}
    \link{Code}{https://github.com/loveberryc/LEO-Gaussian.git}
\end{links}

\section{Introduction}

Dynamic tomographic reconstruction seeks a time-varying attenuation field from sparse projection measurements.
Severe angular/temporal undersampling makes the inverse problem ambiguous: multiple incompatible motions can explain nearly identical projections, yielding drift, tearing, or jitter even when each frame appears plausible \citep{sidky2008tv,reed2021dynamicct}.
Analysis-by-synthesis methods optimize a continuous representation through differentiable projections \citep{mildenhall2020nerf,reed2021dynamicct,zha2022naf,cai2024saxnerf}, and radiative Gaussian splatting offers fast explicit primitives for transmission imaging \citep{kerbl2023gaussiansplatting,cai2024xgaussian,zha2024r2gaussian,yu2025x2gaussian}.
The remaining bottleneck is the deformation model: a monolithic high-capacity field can entangle bulk transport with local shape change and exploit sparse-view null spaces.

This paper argues that motion should be modeled \emph{structurally}, not merely \emph{expressively}.
Our key observation is that different deformation channels play fundamentally different roles and exhibit different numerical behavior.
Translation of Gaussian centers is a global, low-frequency transport mode where coherence matters most.
Local expansion and compression are more naturally expressed as covariance scaling (a strain-like degree of freedom).
Rotation updates are particularly delicate, since small steps can induce large covariance perturbations, creating a stiff optimization mode.
These asymmetries suggest that uniformly mixing deformation outputs across channels is suboptimal in severely underdetermined regimes.

We introduce \method{}, a \textbf{structure-first Lagrangian--Eulerian} deformation model.
Sparse Lagrangian anchors parameterize low-rank center corrections propagated through fixed KNN skinning; a factorized Eulerian residual field refines covariance channels for localized strain \citep{chen2022tensorf,cao2023hexplane,fridovich2023kplanes}.
The technical delta from generic control-point-plus-field models is not either module, but their non-interchangeable channel allocation under projection ambiguity: center corrections are weighted toward the anchor scaffold, dense capacity is retained for complementary log-scale strain, and rotation is conservatively damped.
We connect this design to a local Jacobian analysis and comprehensively evaluate reconstruction fidelity, optimization behavior, local anatomy, robustness, and real-data unseen-view prediction under sparse projection ambiguity.

\paragraph{Contributions.}
\begin{itemize}
  \item We formulate a channel-semantic Lagrangian--Eulerian split for projection-only dynamic tomography, restricting duplicate center-transport freedom while preserving dense local strain capacity.
  \item We instantiate the split in radiative Gaussian splatting through a fixed low-rank anchor manifold and anisotropic translation, log-scale, and rotation gains.
  \item We provide a local Jacobian rationale for redundant transport and rotation sensitivity, clarifying the scope and assumptions of the optimization argument.
  \item We demonstrate improved fidelity, temporal coherence, efficiency, robustness, multi-case local anatomical metrics, and real biplane unseen-view performance.
\end{itemize}

\section{Related Work}

\paragraph{Tomographic reconstruction under undersampling.}
Classical CT reconstruction uses analytic backprojection (e.g., FDK~\citep{feldkamp1984practical}) or iterative regularization such as total variation~\citep{sidky2008tv}.
Under angular/temporal undersampling, projection-consistent solutions can still contain artifacts and ambiguous dynamics \citep{reed2021dynamicct}, motivating stronger motion priors.

\paragraph{Implicit neural representations for tomography.}
NeRF-style methods optimize continuous implicit fields against projection losses \citep{mildenhall2020nerf,zha2022naf,cai2024saxnerf}, including dynamic variants with learned warps \citep{reed2021dynamicct,park2021nerfies,pumarola2021dnerf}.
However, expressive space--time fields can overfit sparse projections unless motion is structurally constrained.

\paragraph{Gaussian splatting, controls, and radiative X-ray rendering.}
3D Gaussian Splatting \citep{kerbl2023gaussiansplatting} offers an explicit primitive-based alternative to dense neural fields, and radiative variants extend it to X-ray synthesis and tomography \citep{cai2024xgaussian,zha2024r2gaussian,yu2025x2gaussian}.
Sparse controls and deformation graphs already provide coherent motion propagation \citep{sumner2007embedded,newcombe2015dynamicfusion}, while factorized 4D fields provide efficient local space--time capacity \citep{chen2022tensorf,cao2023hexplane,fridovich2023kplanes}.
We do not claim either ingredient as new. Generic combinations let controls and dense fields remain interchangeable center-motion predictors; under sparse line-integral supervision this preserves duplicate transport directions. Our contribution instead assigns the streams non-interchangeable roles by deformation channel: a fixed control manifold carries bulk transport and the dense field acts primarily as a covariance/strain closure.

\section{Preliminaries and Notation}
\label{sec:prelim}

\paragraph{Dynamic CT.}
Let $x\in\mathbb{R}^3$ denote position, $t\in\mathcal{T}=\{t_1,\ldots,t_T\}$ a discrete acquisition time, and $\rho_t$ the attenuation field.
The calibrated sparse-view measurement is
\begin{equation}
\label{eq:ct-forward}
y_t = \mathcal{P}_t(\rho_t) + \varepsilon_t,
\end{equation}
where $\mathcal{P}_t$ is the discretized X-ray projection operator induced by the scanner geometry and $\varepsilon_t$ denotes noise/model mismatch.
For a detector ray $r_{t,u}$, $\mathcal{P}_t$ corresponds to a line integral under the Beer--Lambert convention~\citep{kak2001principles}.
Sparse dynamic CT is highly underdetermined: many time-varying volumes can match the same projections, so reconstruction needs an explicit motion prior.
Because multiple trajectories may fit the measurements, projection consistency motivates a structured prior that favors anatomically coherent motion.
Our goal is to bias the solution toward coherent transport while preserving local shape change, then assess the reconstruction with volumetric fidelity, landmarks/local structure where available, and held-out measurements.
This is especially relevant to respiratory sequences, where adjacent phases share coherent bulk motion but can differ in local expansion, compression, and boundary motion.
The central modeling question is therefore how to allocate deformation capacity so that global transport is constrained enough to avoid projection-domain shortcuts, while local shape variation remains expressive enough to match anatomical changes.
\begin{figure*}[t]
  \centering
  \includegraphics[width=\textwidth]{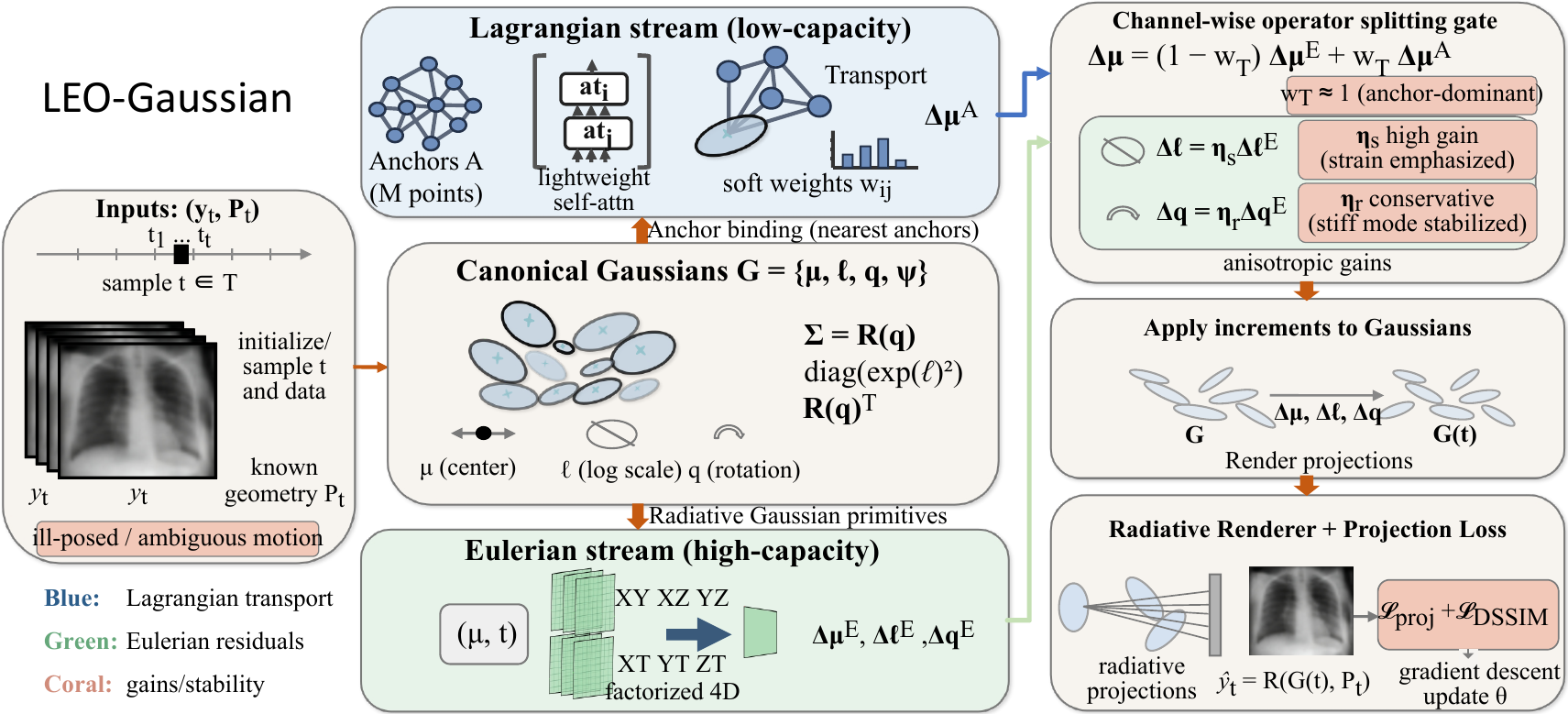}
  \caption{Overview of \method{}. Anchors parameterize low-rank center corrections, while an Eulerian residual predicts covariance increments. Channel-wise splitting (Eq.~\eqref{eq:split}) applies anisotropic gains and updates are applied via Eq.~\eqref{eq:apply} under projection-domain supervision (Eq.~\eqref{eq:lproj}).}
  \label{fig:method_overview}
\end{figure*}
\paragraph{Radiative Gaussian splatting.}
We parameterize $\rho_t$ by a time-dependent Gaussian set $\mathcal{G}(t)$ and predict projections with a differentiable radiative renderer
\[
\hat{y}_t = \mathcal{R}\bigl(\mathcal{G}(t), \mathcal{P}_t\bigr),
\]
where $\mathcal{R}$ implements Gaussian accumulation along calibrated rays and is differentiable with respect to geometry and deformation outputs.

\paragraph{Lagrangian--Eulerian deformation.}
A Lagrangian model tracks sparse material anchors and propagates their motion to primitives, giving coherent low-pass transport.
An Eulerian field predicts residual updates over space--time, giving local flexibility but risking overfit under sparse views.
\method\ combines them by assigning center transport mainly to anchors and covariance residuals to a bounded Eulerian branch.
This separation is deliberately asymmetric.
Centers determine where attenuation mass moves, so unconstrained center displacement can create visually plausible but physically inconsistent motion.
Covariance channels, in contrast, primarily adjust local support, anisotropy, and orientation; they are better suited for residual strain once the main transport path is fixed.
The remainder of the method formalizes this assignment through anchor skinning and channel-wise gains.

\section{Method}
\label{sec:method}

\subsection{Representation and Objective}
We represent a canonical attenuation field by $N$ radiative Gaussian primitives
\[
\mathcal{G}=\{(\mu_i,\ell_i,q_i,\psi_i)\}_{i=1}^N,
\]
where $\mu_i\in\mathbb{R}^3$ is the center, $\ell_i\in\mathbb{R}^3$ is a \emph{log-scale} vector,
and $q_i\in\mathbb{S}^3$ is a unit quaternion; $\psi_i$ contains radiative parameters used by $\mathcal{R}$.
The anisotropic covariance of primitive $i$ is parameterized as
\begin{equation}
\label{eq:cov}
\Sigma_i = R(q_i)\,\mathrm{diag}\bigl(\exp(\ell_i)^2\bigr)\,R(q_i)^\top .
\end{equation}
At time $t$, the deformation model predicts increments
$(\Delta\mu_i(t),\Delta\ell_i(t),\Delta q_i(t))$ and applies the retraction
\begin{equation}
\label{eq:apply}
\begin{aligned}
\mu_i(t) &= \mu_i + \Delta\mu_i(t),\\
\ell_i(t) &= \ell_i + \Delta\ell_i(t),\\
q_i(t) &= \frac{q_i + \Delta q_i(t)}{\|q_i + \Delta q_i(t)\|_2},
\end{aligned}
\end{equation}
yielding $\mathcal{G}(t)$ and $\hat{y}_t=\mathcal{R}(\mathcal{G}(t),\mathcal{P}_t)$.
We supervise directly in projection space:
\begin{equation}
\label{eq:lproj}
\mathcal{L}_{\text{proj}}
= \mathbb{E}_{t\in\mathcal{T}}\!\left[\|\hat{y}_t-y_t\|_{1}\right].
\end{equation}
Radiative parameters are optimized but not explicitly deformed, following R$^{2}$-GS~\citep{zha2024r2gaussian}.
This canonical-to-dynamic factorization is useful for sparse dynamic CT because it decouples what should be shared across phases from what should vary over time.
The canonical Gaussian set stores persistent attenuation structure and provides a stable set of primitives for optimization.
The deformation model then explains temporal variation through a small number of structured channels rather than relearning a separate volume at every phase.
In practice this reduces temporal drift: adjacent phases update the same underlying primitives, so the optimizer cannot independently hallucinate unrelated anatomy in each frame.

\subsection{Lagrangian Anchor Transport and Eulerian Residuals}
We introduce $M$ anchors $\mathcal{A}=\{a_j\}_{j=1}^M$ as sparse material control points.
A lightweight anchor network predicts displacements $\delta_j(t)$, and each Gaussian center binds to its $K$ nearest anchors $\mathcal{N}_K(i)$ with cached soft weights
\begin{equation}
\label{eq:lbs}
\omega_{ij} =
\frac{\exp\!\bigl(-\|\mu_i-a_j\|^2/\tau\bigr)}
{\sum_{j'\in\mathcal{N}_K(i)} \exp\!\bigl(-\|\mu_i-a_{j'}\|^2/\tau\bigr)},
\qquad j\in\mathcal{N}_K(i),
\end{equation}
giving the anchor-induced center update
\begin{equation}
\label{eq:muA}
\Delta\mu_i^{A}(t) = \sum_{j\in\mathcal{N}_K(i)} \omega_{ij}\,\delta_j(t).
\end{equation}
This bottleneck restricts center updates to the shared anchor span because nearby Gaussians use the same fixed neighborhoods; here ``low-capacity'' refers primarily to this spatial rank constraint, not to an assumption that temporal Fourier features cannot express rapid motion.
The fixed canonical binding also preserves material associations rather than reclustering them during deformation.
In parallel, an Eulerian residual field predicts local increments
\begin{equation}
\label{eq:eul}
\bigl(\Delta\mu^{E}(x,t),\Delta\ell^{E}(x,t),\Delta q^{E}(x,t)\bigr)
= \mathcal{E}_{\theta_E}(x,t).
\end{equation}
We evaluate it at $(x,t)=(\mu_i,t)$ and implement it with a factorized 4D field; architectural details are in Appendix~\appMethodDetails{}.
The anchor branch is intentionally low-capacity: anchor tokens combine a positional embedding with a Fourier time embedding, pass through a lightweight set encoder, and output $\delta_j(t)$ through a shallow displacement head.
This gives a compact motion scaffold whose rank is controlled by $M$, while the Eulerian branch remains spatially dense enough to explain localized deformation residuals.
The two branches therefore play different roles: anchors provide anatomical coherence and long-range coupling; Eulerian residuals provide local strain corrections that would be difficult to represent with a sparse control-point basis alone.

\subsection{Channel-Wise Lagrangian--Eulerian Operator Splitting}
\label{sec:splitting}

Rather than mixing streams by one scalar, we use channel-wise gains: transport weight $w_T$, log-scale gain $\eta_s$, and rotation gain $\eta_r$:
\begin{align}
\label{eq:split}
\Delta\mu_i(t) &= (1-w_T)\,\Delta\mu_i^{E}(\mu_i,t) + w_T\,\Delta\mu_i^{A}(t), \\
\Delta\ell_i(t) &= \eta_s\,\Delta\ell_i^{E}(\mu_i,t), \\
\Delta q_i(t) &= \eta_r\,\Delta q_i^{E}(\mu_i,t).
\end{align}
Center motion is therefore anchor-dominant ($w_T\approx1$), log-scale remains an Eulerian strain-like residual, and rotation is damped by a small trust-region gain.
This structured split removes most redundant transport capacity while preserving local covariance flexibility.

\paragraph{Channel semantics.}
The split is motivated by the different physical and numerical roles of the three deformation channels.
Translation determines bulk anatomical transport and is the most vulnerable to sparse-view ambiguity; weighting it toward the anchor manifold is intended to suppress high-frequency motion drift.
Log-scale changes the covariance eigenvalues and naturally represents expansion/compression, so it is a useful Eulerian residual channel for local strain.
Rotation changes covariance orientation and can induce large changes for anisotropic Gaussians; damping it avoids a stiff mode while still allowing conservative orientation refinement.
In practice we set $w_T=0.99$ rather than exactly $1$ so that the shared Eulerian trunk still receives translation-related gradients during joint learning.

\subsection{Objective}
The full training loss adds lightweight regularization to Eq.~\eqref{eq:lproj}:
\begin{equation}
\label{eq:loss}
\mathcal{L}
=
\mathcal{L}_{\text{proj}}
+\lambda_{\text{dssim}}\,\mathcal{L}_{\text{dssim}}
+\lambda_{\text{TV}}\,\mathcal{L}_{\text{TV}}.
\end{equation}
We optimize
\[
\Theta=\bigl\{\mathcal{G},\,\theta_A,\,\theta_E\bigr\},
\qquad
\Theta^\star=\arg\min_{\Theta}\ \mathcal{L}(\Theta).
\]
The D-SSIM and 4DTV terms follow X$^{2}$-GS~\citep{yu2025x2gaussian}; exact weights, schedules, and network hyperparameters are given in Appendix~\appMethodDetails.

\begin{algorithm}[tb]
\caption{Training structure-first Lagrangian--Eulerian splatting}
\label{alg:train}
\begin{algorithmic}[1]
\STATE Initialize canonical Gaussians $\mathcal{G}$ and deformation parameters $(\theta_A,\theta_E)$
\FOR{iterations $=1$ to $N_{\mathrm{iter}}$}
  \STATE Sample $t\in\mathcal{T}$ and the corresponding measurement $(y_t,\mathcal{P}_t)$
  \STATE Predict anchor displacements $\{\delta_j(t)\}$ and compute $\Delta\mu_i^{A}(t)$ via Eq.~\eqref{eq:muA}
  \STATE Query Eulerian residuals at $(\mu_i,t)$ via Eq.~\eqref{eq:eul}
  \STATE Fuse channels with Eq.~\eqref{eq:split}, apply Eq.~\eqref{eq:apply}, and render $\hat{y}_t$
  \STATE Update $\Theta$ by differentiating the loss in Eq.~\eqref{eq:loss}
\ENDFOR
\end{algorithmic}
\end{algorithm}

\paragraph{Computational considerations.}
The representation is designed so that the additional Lagrangian structure does not remove the main efficiency advantage of Gaussian splatting.
Anchor displacements are predicted for only $M$ control points, with $M\ll N$, and the KNN weights in Eq.~\eqref{eq:lbs} are cached after initialization.
Thus, center transport is obtained by a sparse weighted aggregation rather than a dense per-Gaussian high-capacity motion network.
The Eulerian field is still queried per primitive, but its most ambiguous role--bulk translation--is strongly down-weighted by Eq.~\eqref{eq:split}.
This lowers redundant optimization degrees of freedom while retaining the differentiable rendering path and GPU-friendly primitive operations.
The observed speedup in Table~\ref{tab:short_long_time} is consistent with this design: the method improves fidelity while reducing the amount of deformation capacity spent on duplicated transport.
\begin{table*}[t]
  \centering
  \small
  \begingroup
  \renewcommand{\arraystretch}{0.92}
  \setlength{\tabcolsep}{1mm}
  \begin{tabular}{lcccccccccccc}
  \toprule
  \multirow{2}{*}{Method} & \multicolumn{2}{c}{Patient1} & \multicolumn{2}{c}{Patient2} & \multicolumn{2}{c}{Patient3} & \multicolumn{2}{c}{Patient4} & \multicolumn{2}{c}{Patient5} & \multicolumn{2}{c}{Average} \\
  \cmidrule(lr){2-3} \cmidrule(lr){4-5} \cmidrule(lr){6-7} \cmidrule(lr){8-9} \cmidrule(lr){10-11} \cmidrule(lr){12-13}
  & PSNR & SSIM & PSNR & SSIM & PSNR & SSIM & PSNR & SSIM & PSNR & SSIM & PSNR & SSIM \\
\midrule
FDK-init & \tabnum{34.47} & \tabnum{0.836} & \tabnum{25.05} & \tabnum{0.624} & \tabnum{34.23} & \tabnum{0.826} & \tabnum{28.05} & \tabnum{0.709} & \tabnum{25.25} & \tabnum{0.638} & \tabnum{29.41} & \tabnum{0.727} \\
 NeRF~\citep{mildenhall2020nerf} & \tabnum{40.85} & \tabnum{0.964} & \tabnum{32.87} & \tabnum{0.917} & \tabnum{33.43} & \tabnum{0.897} & \tabnum{33.66} & \tabnum{0.922} & \tabnum{34.29} & \tabnumB{0.955} & \tabnum{35.02} & \tabnum{0.931} \\
NAF~\citep{zha2022naf} & \tabnum{38.21} & \tabnum{0.945} & \tabnum{31.73} & \tabnum{0.875} & \tabnum{34.11} & \tabnum{0.900} & \tabnum{33.95} & \tabnum{0.911} & \tabnum{31.74} & \tabnum{0.927} & \tabnum{33.95} & \tabnum{0.912} \\
 SAX-NeRF~\citep{cai2024saxnerf} & \tabnum{37.21} & \tabnum{0.961} & \tabnum{31.53} & \tabnumU{0.938} & \tabnum{36.71} & \tabnum{0.929} & \tabnum{34.30} & \tabnumU{0.944} & \tabnum{33.14} & \tabnum{0.947} & \tabnum{34.58} & \tabnum{0.942} \\
3D-GS~\citep{kerbl2023gaussiansplatting} & \tabnum{34.19} & \tabnum{0.847} & \tabnum{22.96} & \tabnum{0.713} & \tabnum{32.53} & \tabnum{0.840} & \tabnum{26.32} & \tabnum{0.793} & \tabnum{29.89} & \tabnum{0.812} & \tabnum{29.18} & \tabnum{0.801} \\
X-GS~\citep{cai2024xgaussian} & \tabnum{38.00} & \tabnum{0.903} & \tabnum{25.32} & \tabnum{0.739} & \tabnum{33.54} & \tabnum{0.854} & \tabnum{28.69} & \tabnum{0.807} & \tabnum{28.77} & \tabnum{0.793} & \tabnum{30.86} & \tabnum{0.819} \\
 R$^{2}$-GS~\citep{zha2024r2gaussian} & \tabnum{40.51} & \tabnum{0.966} & \tabnum{33.75} & \tabnum{0.921} & \tabnum{39.66} & \tabnum{0.956} & \tabnum{36.45} & \tabnum{0.938} & \tabnum{35.09} & \tabnum{0.937} & \tabnum{37.09} & \tabnum{0.943} \\
 X$^{2}$-GS~\citep{yu2025x2gaussian} & \tabnumU{44.60} & \tabnumU{0.978} & \tabnumU{35.32} & \tabnum{0.935} & \tabnumU{43.22} & \tabnumU{0.972} & \tabnumU{37.18} & \tabnum{0.942} & \tabnumU{36.36} & \tabnum{0.947} & \tabnumU{39.34} & \tabnumU{0.955} \\
 \addlinespace[0.2em]
 \rowcolor{gray!15} \textbf{Ours} & \tabnumB{45.65} & \tabnumB{0.982} & \tabnumB{36.50} & \tabnumB{0.947} & \tabnumB{45.58} & \tabnumB{0.981} & \tabnumB{38.91} & \tabnumB{0.956} & \tabnumB{36.55} & \tabnumU{0.948} & \tabnumB{40.64} & \tabnumB{0.963} \\
 \addlinespace[0.2em]
 \multicolumn{13}{c}{\textit{150 views (50\%)}} \\
 \addlinespace[0.2em]
 FDK-init & \tabnum{34.48} & \tabnum{0.836} & \tabnum{24.66} & \tabnum{0.611} & \tabnum{34.18} & \tabnum{0.837} & \tabnum{27.72} & \tabnum{0.703} & \tabnum{24.94} & \tabnum{0.627} & \tabnum{29.20} & \tabnum{0.723} \\
 R$^{2}$-GS~\citep{zha2024r2gaussian} & \tabnum{39.29} & \tabnum{0.950} & \tabnum{32.20} & \tabnum{0.889} & \tabnum{38.46} & \tabnum{0.941} & \tabnumU{34.92} & \tabnum{0.913} & \tabnum{33.61} & \tabnum{0.915} & \tabnum{35.70} & \tabnum{0.922} \\
 X$^{2}$-GS~\citep{yu2025x2gaussian} & \tabnumU{43.32} & \tabnumU{0.974} & \tabnumU{32.72} & \tabnumU{0.905} & \tabnumU{40.37} & \tabnumU{0.956} & \tabnum{34.54} & \tabnumU{0.916} & \tabnumU{35.39} & \tabnumU{0.937} & \tabnumU{37.27} & \tabnumU{0.938} \\
 \addlinespace[0.2em]
 \rowcolor{gray!15} \textbf{Ours} & \tabnumB{45.27} & \tabnumB{0.981} & \tabnumB{34.70} & \tabnumB{0.933} & \tabnumB{43.27} & \tabnumB{0.975} & \tabnumB{35.84} & \tabnumB{0.944} & \tabnumB{35.95} & \tabnumB{0.942} & \tabnumB{39.01} & \tabnumB{0.955} \\
 \addlinespace[0.3em]
 \multicolumn{13}{c}{\textit{60 views (20\%)}} \\
 \addlinespace[0.2em]
 FDK-init & \tabnum{34.70} & \tabnum{0.837} & \tabnum{23.73} & \tabnum{0.579} & \tabnum{33.32} & \tabnum{0.825} & \tabnum{27.11} & \tabnum{0.682} & \tabnum{24.40} & \tabnum{0.606} & \tabnum{28.65} & \tabnum{0.706} \\
 R$^{2}$-GS~\citep{zha2024r2gaussian} & \tabnum{38.80} & \tabnum{0.944} & \tabnum{31.71} & \tabnum{0.874} & \tabnum{38.33} & \tabnum{0.935} & \tabnum{34.42} & \tabnum{0.903} & \tabnum{32.96} & \tabnum{0.900} & \tabnum{35.24} & \tabnum{0.911} \\
 X$^{2}$-GS~\citep{yu2025x2gaussian} & \tabnumU{42.70} & \tabnumU{0.967} & \tabnumU{31.93} & \tabnumU{0.890} & \tabnumU{38.93} & \tabnumU{0.949} & \tabnumU{34.49} & \tabnumU{0.914} & \tabnumU{34.14} & \tabnumU{0.914} & \tabnumU{36.44} & \tabnumU{0.927} \\
 \addlinespace[0.2em]
 \rowcolor{gray!15} \textbf{Ours} & \tabnumB{43.53} & \tabnumB{0.973} & \tabnumB{33.64} & \tabnumB{0.906} & \tabnumB{39.38} & \tabnumB{0.955} & \tabnumB{35.66} & \tabnumB{0.925} & \tabnumB{34.37} & \tabnumB{0.915} & \tabnumB{37.32} & \tabnumB{0.935} \\
  \bottomrule
  \end{tabular}
  \endgroup
  \caption{Quantitative comparison on DIR. We report average 3D reconstruction PSNR/SSIM over time for five patients under sparse-view acquisition. ``FDK-init'' denotes the iteration-1 static phase-averaged Gaussian initialization, not per-phase FDK reconstruction.}
  \label{tab:dir_main}
  \end{table*}

\begin{table*}[t]
\centering
\small
\begin{tabular}{lcccccc}
 \toprule
 \multirow{2}{*}{Method} & \multicolumn{2}{c}{TCIA-Average} & \multicolumn{2}{c}{XCAT} & \multicolumn{2}{c}{SPARE-Average}\\
 \cmidrule(lr){2-3} \cmidrule(lr){4-5} \cmidrule(lr){6-7}
 & PSNR & SSIM & PSNR & SSIM & PSNR & SSIM \\
 \midrule
 FDK-init & \tabnum{26.38} & \tabnum{0.541} & \tabnum{26.19} & \tabnum{0.550} & \tabnum{14.25} & \tabnum{0.359} \\
  R$^{2}$-GS~\citep{zha2024r2gaussian} & \tabnumU{34.75} & \tabnum{0.912} & \tabnumB{32.52} & \tabnumU{0.906} & \tabnum{31.12} & \tabnum{0.908} \\
  X$^{2}$-GS~\citep{yu2025x2gaussian} & \tabnum{34.26} & \tabnumU{0.914} & \tabnum{30.71} & \tabnum{0.905} & \tabnumU{32.24} & \tabnumU{0.922} \\
 \addlinespace[0.2em]
 \rowcolor{gray!15} \textbf{Ours} & \tabnumB{35.01} & \tabnumB{0.924} & \tabnumU{32.06} & \tabnumB{0.919} & \tabnumB{33.53} & \tabnumB{0.930}\\
\bottomrule
\end{tabular}
\caption{Quantitative results on TCIA-4D-Lung, SPARE and XCAT. Metrics are reported as 3D PSNR/SSIM averaged over time; ``FDK-init'' is the static iteration-1 initialization baseline.}
\label{tab:4dlung_spare_main}
\end{table*}
\section{Theoretical Analysis}
\label{sec:theory}

We give a local measurement-space analysis (not a global convergence, physical-transport, or unrestricted-conditioning claim); Appendix~\appTheory{} contains the weighted Gauss--Newton formulation, a local non-convex basin result, proofs, and ray-integral derivations.
Let $r(\theta)=\hat{y}(\theta)-y$ be the stacked projection residual.
Around a reference point $\theta^\star$,
\begin{equation}
\label{eq:lin-main}
r(\theta^\star+\Delta)\approx r(\theta^\star)+J\Delta,
\qquad
J\coloneqq \nabla_\theta r(\theta^\star).
\end{equation}
The spectrum of this local Jacobian controls conditioning. With Jacobian blocks for anchor transport, Eulerian center transport, log-scale, and rotation, Eq.~\eqref{eq:split} yields
\begin{equation}
\label{eq:jsplit-main}
J_{\text{split}}
=\bigl[w_T J_A,\ (1-w_T)J_{E\mu},\ \eta_s J_{E\ell},\ \eta_r J_{Eq}\bigr].
\end{equation}
Thus $(w_T,\eta_s,\eta_r)$ act as a structured block preconditioner: they suppress duplicate transport columns, preserve complementary strain columns, and damp stiff rotation columns.

\paragraph{Redundant transport.}
Both anchor motion and Eulerian translation can explain the same sparse-view measurement changes, creating cancellation directions.
Let $\Pi_A$ be the orthogonal projector onto $\operatorname{col}(J_A)$.
\begin{assumption}[Near-redundant transport directions]
\label{ass:redundant-main}
There exists a nonzero $v\in\operatorname{col}(J_{E\mu})$ such that
\[
\|(I-\Pi_A)v\|_2 \le \varepsilon \|v\|_2
\quad\text{for some }\varepsilon\in[0,1].
\]
\end{assumption}

\begin{theorem}[Redundant transport implies a small singular value]
\label{thm:smallsv-main}
Assume Assumption~\ref{ass:redundant-main} and that $J_A$ has full column rank.
Let $J_\mu\coloneqq [w_TJ_A,\ (1-w_T)J_{E\mu}]$ be the center-transport Jacobian induced by Eq.~\eqref{eq:split}.
Then
\[
\sigma_{\min}(J_\mu)\ \le\ (1-w_T)\,\varepsilon\,\|J_{E\mu}\|_2.
\]
Consequently, when $\varepsilon$ is small (Eulerian transport largely overlaps anchor transport),
choosing $w_T$ close to $1$ strongly damps updates through the redundant Eulerian-transport pathway, although the algebraic condition number of the full joint block can still be inflated by the small $(1-w_T)$ scaling.
\end{theorem}
Therefore we use $w_T\approx1$ to make anchors the dominant center-motion parameterization while retaining a small Eulerian residual for joint learning.

\paragraph{Complementary strain and stiff rotation.}
For an isotropic Gaussian integrated along a ray, the line integral has the form
$I(d,\sigma)\propto \sigma \exp(-\|d\|_2^2/(2\sigma^2))$, where $d$ is the perpendicular ray offset.
Writing $\eta=\log\sigma$, differentiation gives, up to the shared radiative amplitude,
\begin{equation}
\label{eq:odd-even-main}
\begin{aligned}
\frac{\partial I}{\partial \mu}&= -\frac{d}{\sigma^2}I
\quad\text{(odd in $d$)},\\
\frac{\partial I}{\partial \eta}&= \Bigl(1+\frac{\|d\|_2^2}{\sigma^2}\Bigr)I
\quad\text{(even in $d$)}.
\end{aligned}
\end{equation}
Aggregated over many rays/angles, this odd/even structure makes translation and log-scale sensitivities weakly correlated, so $\eta_s$ strengthens strain-like directions without duplicating transport.
By contrast, covariance rotation has a commutator perturbation $\Delta\Sigma\approx\Omega\Sigma-\Sigma\Omega$ with
\[
\|\Delta\Sigma\|_2 \le (\lambda_{\max}(\Sigma)-\lambda_{\min}(\Sigma))\|\Omega\|_2,
\]
so anisotropic Gaussians amplify rotation-induced changes.
A small $\eta_r$ acts as a trust region and keeps the linearization in Eq.~\eqref{eq:lin-main} reliable.

\begin{figure*}[t]
  \centering
  \includegraphics[width=\textwidth]{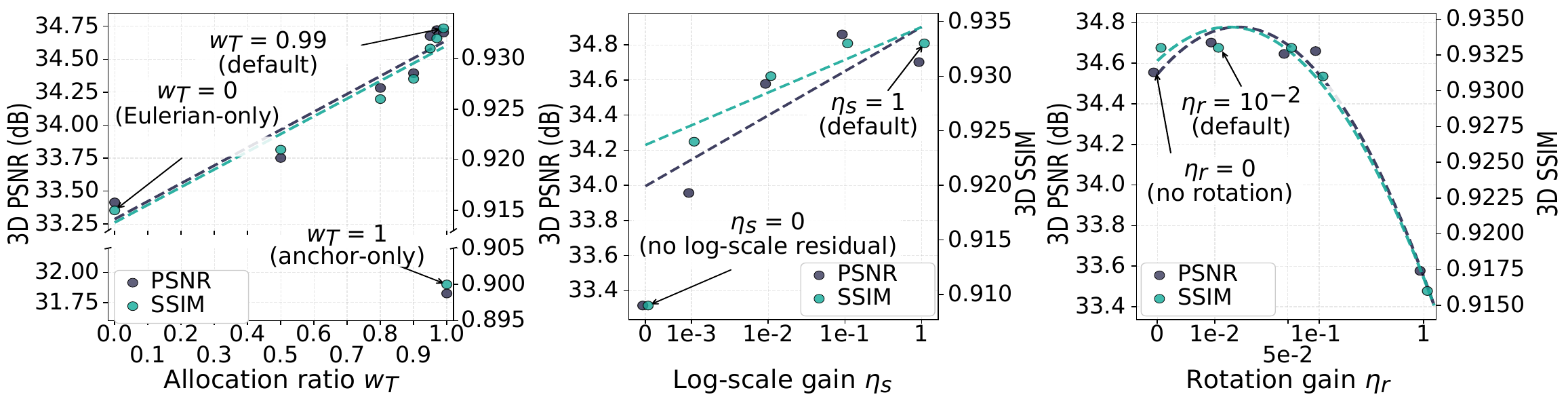}
  \caption{Sensitivity to the channel-wise gains $(w_T,\eta_s,\eta_r)$ on DIR (3D PSNR/SSIM).}
  \label{fig:component_hparam}
\end{figure*}
\section{Experiments}
\label{sec:experiments}
\begin{table}[t]
\centering
\small
\begingroup
\renewcommand{\arraystretch}{0.95}
\begin{tabular}{lcc}
\toprule
Speed $\uparrow$ & X$^{2}$-GS~\citep{yu2025x2gaussian} & Ours \\
\midrule
DIR-Patient1 & 7.60 it/s & \textbf{14.46 it/s} \\
DIR-Patient2 & 4.81 it/s & \textbf{9.81 it/s} \\
DIR-Patient3 & 7.98 it/s & \textbf{13.02 it/s} \\
DIR-Patient4 & 6.06 it/s & \textbf{10.83 it/s} \\
DIR-Patient5 & 4.17 it/s & \textbf{9.22 it/s} \\
DIR-Average  & 6.12 it/s & \textbf{11.47 it/s} \\
\bottomrule
\end{tabular}
\endgroup
\caption{Runtime comparison (iterations per second, it/s) between X$^{2}$-GS~\citep{yu2025x2gaussian} and our method on DIR. All runs use one NVIDIA RTX 4080 SUPER GPU; \method\ is nearly $2\times$ faster.}
\label{tab:short_long_time}
\end{table}

\begin{table*}[t]
\centering
\begingroup
\renewcommand{\arraystretch}{0.98}
\begin{tabular}{lcccc}
\toprule
Method & PSNR $\uparrow$ & SSIM $\uparrow$ & Temporal-L1 $\downarrow$ & Temporal-SSIM $\uparrow$ \\
\midrule
X$^{2}$-GS~\citep{yu2025x2gaussian} & 37.27 & 0.938 & 0.0049 & 0.9889 \\
\rowcolor{gray!15} \textbf{Ours} & \textbf{38.99} & \textbf{0.955} & \textbf{0.0041} & \textbf{0.9921} \\
\bottomrule
\end{tabular}
\endgroup
\caption{Fidelity (3D PSNR/SSIM) and temporal smoothness (Temporal-L1/Temporal-SSIM) on DIR Patient1--5 at 150 views; metric definitions are in Appendix~\appTemporalMetrics{} and per-case temporal results are in Appendix~\appExtraExperiments{}.}
\label{tab:temporal_metrics_dir}
\end{table*}
\begin{table*}[t]
\centering
\begingroup
\renewcommand{\arraystretch}{0.92}
\begin{tabular}{llccc}
\toprule
Setting & Metric & R$^{2}$-GS & X$^{2}$-GS & Ours \\
\midrule
Held-out-angle training & 3D PSNR/SSIM $\uparrow$ & 35.66 / 0.921 & 37.01 / 0.936 & \textbf{38.55 / 0.951} \\
Local fidelity & HFEN $\downarrow$ & 1.385 & 0.825 & \textbf{0.701} \\
Local fidelity & TRE mean / 95\% $\downarrow$ (mm) & 3.68 / 7.85 & 3.21 / 7.27 & \textbf{1.54 / 5.00} \\
Local ROI & 3D PSNR/SSIM $\uparrow$ & 31.69 / 0.934 & 33.09 / 0.957 & \textbf{36.03 / 0.979} \\
Phase noise & 3D PSNR/SSIM $\uparrow$ & \textbf{35.70} / 0.922 & 35.13 / 0.925 & 34.83 / \textbf{0.930} \\
Angle jitter & 3D PSNR/SSIM $\uparrow$ & 36.84 / 0.935 & 36.98 / 0.936 & \textbf{38.65 / 0.951} \\
Real biplane X-ray & 2D PSNR/SSIM $\uparrow$ & -- & 28.724 / 0.959 & \textbf{32.543 / 0.966} \\
Real biplane X-ray & Runtime $\downarrow$ & -- & 8h53m & \textbf{4h25m} \\
\bottomrule
\end{tabular}
\endgroup
\caption{Additional validation beyond global PSNR/SSIM. DIR rows report the mean over all DIR cases under 150 views; per-case results are provided in Appendix~\appDiagnostics{}. Held-out-angle training removes a subset of projection angles before evaluating the resulting 3D reconstruction; HFEN, TRE, and ROI target local anatomical fidelity; phase noise and angle jitter test acquisition/motion perturbations. The real biplane X-ray result uses unseen 2D projections because paired CT is not ethically available.}
\label{tab:add_validation}
\end{table*}
\subsection{Experimental Setup}
\paragraph{Datasets.}
We evaluate \method\ on four public 4D CT benchmarks: DIR~\citep{DIR}, TCIA-4D-Lung~\citep{TCIA,TCIA-4D-Lung,hugo2017longitudinal}, SPARE~\citep{SPARE}, and XCAT~\citep{XCAT}.
We use TIGRE~\citep{TIGRE} to simulate sparse-view acquisition and sample projections over $0$--$360^\circ$.
To stress the severely underdetermined regime, we additionally evaluate DIR at 50\% and 20\% views (Table~\ref{tab:dir_main}) and report held-out-view, perturbation, and real biplane X-ray deployment results.
The public benchmarks cover different anatomical and acquisition regimes: DIR emphasizes respiratory deformation, TCIA-4D-Lung provides clinical 4D lung scans, SPARE tests additional patient variability, and XCAT provides a controlled digital phantom.
Using the same method configuration across these datasets is important because sparse-view dynamic CT methods can otherwise appear strong through dataset-specific tuning.
Each sequence has ten phases. The 300/150/60-view protocols allocate 30/15/6 views per phase, deterministically interleaved over $0$--$360^\circ$ so every phase spans the angular range.
All methods receive identical projection indices, phase labels, geometry, detector sampling, and noise; Table~\ref{tab:4dlung_spare_main} uses 300 views for TCIA-4D-Lung, XCAT, and SPARE.

\paragraph{Metrics and comparison methods.}
We report 3D PSNR/SSIM for reconstruction fidelity, Temporal-L1/Temporal-SSIM for temporal coherence (Appendix~\appTemporalMetrics), and HFEN (high-frequency error norm), TRE (target registration error), and ROI metrics for local anatomical fidelity.
We use the standard definition of SSIM~\citep{SSIM}.
PSNR/SSIM measure global volumetric fidelity, but they can underweight small boundary errors that are clinically relevant in moving anatomy.
HFEN emphasizes high-frequency structure, TRE evaluates landmark motion accuracy, and ROI metrics focus on localized anatomical regions where sparse-view hallucination is most concerning.
Temporal metrics are reported as complementary diagnostics rather than stand-alone success criteria, since overly static reconstructions can score well on smoothness while failing to reconstruct phase-specific anatomy.

We compare against analytic reconstruction, implicit neural fields, radiative Gaussian splatting baselines, and additional operator-learning/diffusion/physics-informed baselines in Appendix~\appDiagnostics.
Official implementations and default settings are used whenever available under matched geometry and view budgets.

\paragraph{Implementation summary.}
We optimize per patient from scratch with Adam~\citep{Adam} on a single GPU under a fixed compute budget.
Unless stated otherwise, \method\ uses $M=1024$ anchors and the default gains in Eq.~\eqref{eq:split}, $(w_T,\eta_s,\eta_r)=(0.99,1.0,0.01)$.
Full optimization and learning-rate details are deferred to Appendix~\appMethodDetails{} for reproducibility.
No patient-specific ground-truth volumes are used to train a cross-case prior for \method; each reconstruction is obtained from the projections of the target case.
This separates our setting from supervised operator-learning baselines and makes the comparison reflect the strength of the deformation prior and projection-domain optimization rather than memorized anatomical statistics.

\subsection{Main Results}
\label{sec:main_results}
Table~\ref{tab:dir_main} reports per-patient and average performance on DIR.
\method\ achieves the best overall fidelity and remains consistently ahead of the strongest radiative-Gaussian baseline (X$^{2}$-GS~\citep{yu2025x2gaussian}).
The advantage persists as the view budget shrinks from $300$ to $60$ views.
This consistency is important because aggressive view reduction increases the null space of the projection operator and makes motion ambiguity more severe.
The gains are consistent rather than monotone across budgets, supporting the split as a useful optimization prior.

Table~\ref{tab:4dlung_spare_main} summarizes results on TCIA-4D-Lung, XCAT, and SPARE.
Across these benchmarks, \method\ gives the best average SSIM and improves most average PSNR/SSIM entries over prior radiative-Gaussian reconstruction~\citep{cai2024xgaussian,zha2024r2gaussian,yu2025x2gaussian}; R$^{2}$-GS has slightly higher XCAT PSNR, while \method\ has higher XCAT SSIM.
We include per-case breakdowns for TCIA-4D-Lung and SPARE in Appendix~\appExtraExperiments.
We provide qualitative comparisons on DIR in Appendix~\appQualitativeDIR.
Qualitatively, the structured correction model reduces tearing and temporal drift, while the Eulerian covariance residuals preserve local boundaries that are blurred by overly rigid motion models.

\method\ is computationally attractive: it runs nearly $2\times$ faster than X$^{2}$-GS~\citep{yu2025x2gaussian} under the same optimization budget (Table~\ref{tab:short_long_time}).
The speedup is primarily objective-level: \method\ uses one render per step, whereas the published X$^{2}$-GS objective additionally performs periodic-prior rendering and dense volume TV.

\subsection{Stress Tests, Local Fidelity, and Real Deployment}
Table~\ref{tab:add_validation} summarizes additional evaluations motivated by sparse-view hallucination, clinical relevance, and simulation-to-real concerns, with all DIR entries averaged over Patients1--5 and per-case values reported in Appendix~\appDiagnostics.
In the held-out split, training excludes $20\%$ of projection angles and the mean 3D reconstruction result improves from 37.01/0.936 to 38.55/0.951 over X$^{2}$-GS, arguing against simple training-view memorization across the DIR cohort.
The five-case HFEN, TRE, and landmark-centered ROI results show that the gain transfers beyond global PSNR/SSIM to high-frequency boundaries and landmark correspondence rather than relying on one favorable DIR case.
Together, these complementary metrics provide stronger anatomical evidence: TRE assesses landmark correspondence, while temporal metrics characterize motion smoothness.

Under respiratory phase perturbation, \method\ achieves the highest average SSIM (0.930), while remaining competitive with the highest PSNR of 35.70 dB from R$^{2}$-GS.
Finally, on a real biplane X-ray deployment with unseen-view 2D evaluation, \method\ improves PSNR/SSIM from $28.724/0.959$ to $32.543/0.966$ while reducing runtime from $8$h$53$m to $4$h$25$m.
Since acquiring paired CT solely for benchmarking would add radiation exposure, we report this ethically feasible projection-domain validation.
Together, these checks stress three failure modes of sparse dynamic tomography: memorization of observed angles, hallucinated local structures, and simulation-to-real degradation.
The consistent improvements across these axes suggest that the Lagrangian--Eulerian split provides a useful inductive bias rather than simply overfitting the primary benchmark metric.

This projection-domain test is a clinically practical complement to, but not a substitute for, paired 3D CT validation.

We evaluate temporal consistency using Temporal-L1 and Temporal-SSIM between consecutive phases.
Table~\ref{tab:temporal_metrics_dir} reports results on DIR Patient1--5.
Temporal-L1/Temporal-SSIM measure \emph{smoothness}, not correctness, and should be interpreted jointly with reconstruction fidelity.
Unlike a trivially static reconstruction, \method\ improves both temporal metrics and PSNR/SSIM over X$^{2}$-GS~\citep{yu2025x2gaussian}.
Per-case results in Appendix~\appExtraExperiments{} show that no single patient drives the average.

\subsection{Ablations and Analysis}
\label{sec:ablation}
Figure~\ref{fig:component_hparam} systematically evaluates the proposed channel allocation and its sensitivity on DIR.
The sweep supports an interior allocation: exact residual-translation removal is worse, scale is necessary, and large rotation gains are less stable.
Matched controls and post-hoc measurements indicate that fidelity gains arise primarily from asymmetric channel weighting; trained centers move little, and anchors mainly provide compact correction structure, coherent optimization, and efficiency rather than evidence of large-scale physical transport.
Together with anchor-count, degraded-initialization, multi-seed, frozen-canonical, and learned-prior comparisons in Appendix~\appDiagnostics, these results support one shared default $(w_T,\eta_s,\eta_r)=(0.99,1,10^{-2})$ across datasets.
Here $w_T$ allocates center correction between parameterizations rather than bounding physical displacement amplitude.
The ablations also clarify why the method is trained end-to-end rather than as a frozen-canonical module: joint optimization lets the canonical set and the two streams specialize together.
Anchor-count sweeps indicate a broad operating range once the scaffold has sufficient coverage, while the fixed binding preserves the intended rank bottleneck and material consistency.

\subsection{Limitations}
Our current evaluation focuses on respiratory motion, where measured center motion is small; the method should therefore not be interpreted as recovering registration-quality particle trajectories from anchors alone.
More irregular dynamics may require extending the proposed Lagrangian--Eulerian decoupling while preserving its separation of coherent correction and local residual deformation. Beyond medical CT, future work will explore the broader impact of this approach; incorporating color and appearance could extend this structure-first formulation to dynamic scene representation and world-model construction.

\section{Conclusion}
We presented \method{}, a structure-first Lagrangian--Eulerian deformation model for dynamic radiative Gaussian splatting.
By allocating center correction and covariance residuals with channel-wise operator splitting, we improve fidelity, temporal coherence, robustness, and nearly $2\times$ objective-level optimization speed.
Experiments attribute accuracy primarily to asymmetric channel weighting and anchors mainly to compact correction structure, coherent optimization, and efficiency.
Real-data unseen-projection evidence further supports this deformation prior beyond controlled simulation.

\section*{Acknowledgments}
This study was supported by Noncommunicable Chronic Diseases-National Science and Technology Major Project (2026ZD0555600, 2026ZD0555601).
We thank Chengdu for fond memories of countless Sichuan meals and rainy nights accompanying the first author's best moments.

\bibliography{AAAI27_Submission}

\clearpage
\raggedbottom
\makeatletter
\setlength{\@dblfptop}{0pt}
\makeatother
\appendix
\setcounter{secnumdepth}{2}
\section{Method and Implementation Details}
\label{app:method_details}

This section provides implementation details required to reproduce the results in the main paper.

\subsection{Canonical Gaussian initialization}
We initialize the canonical Gaussian set $\mathcal{G}$ by first reconstructing a coarse volume using FDK~\citep{feldkamp1984practical} from the input projections, thresholding the volume, and sampling voxel locations as Gaussian centers.
We use $N=50{,}000$ Gaussians, density threshold $0.05$, and density rescale $0.15$.
Initial densities are proportional to the thresholded FDK attenuation values after rescaling.
Unless otherwise stated, log-scales are initialized from the local spacing of neighboring sampled centers with an isotropic covariance, and rotations are initialized to the identity quaternion.
This gives a neutral canonical orientation before the learned deformation and the conservative rotation channel refine local anisotropy.

\subsection{Lagrangian anchor transport network}
Anchors are initialized by farthest point sampling (FPS) from the initial Gaussian centers.
We use $M=1024$ anchors and bind each Gaussian to its $K=10$ nearest anchors.
KNN weights are computed by a distance-based softmax with temperature $\tau=0.01$.

The anchor network is a lightweight Transformer encoder~\citep{vaswani2017attention}.
Each anchor token concatenates:
(i) a positional embedding implemented as a two-layer MLP $\mathbb{R}^3\to\mathbb{R}^{32}$ (Linear--ReLU--Linear), and
(ii) a Fourier time embedding of dimension $16$ using $8$ sinusoidal frequency bands.
The concatenated token is linearly projected to transformer width $d=64$.
We use $2$ encoder layers with $4$ attention heads, feedforward width $4d$, GELU activations, and dropout $0.1$.
The displacement head is Linear$(64,64)$--GELU--Linear$(64,3)$.

\subsection{Eulerian factorized 4D field}
The Eulerian stream is implemented as a HexPlane factorization~\citep{cao2023hexplane} over $(x,y,z,t)$ followed by small MLP decoders.
The factorization instantiates all 2D coordinate pairs among $(x,y,z,t)$, i.e., six planes $\{xy,xz,xt,yz,yt,zt\}$.
At each resolution level, features are bilinearly sampled from each plane and fused by element-wise products over the six pairwise features, yielding a per-level feature of dimension $32$.
We use a multi-resolution pyramid with spatial scales $\{1,2,4,8\}$.
The base grid resolution is $[64,64,64,150]$ for $(x,y,z,t)$; the temporal resolution is fixed at $150$ across levels.
Concatenating the four levels yields a $128$-D feature per query.

Time is additionally encoded by a small MLP (Linear$(9,64)$--ReLU--Linear$(64,32)$) using $4$ Fourier frequencies.
The resulting $32$-D time feature is concatenated with the $128$-D HexPlane feature, and the deformation decoder has width $64$ with a shared trunk given by a single linear layer mapping $160\to 64$.
It is followed by lightweight translation, log-scale, and rotation heads. The translation and log-scale heads use ReLU--Linear$(64,64)$--ReLU--Linear$(64,3)$, while the rotation head changes the final output dimension to $4$.

\subsection{Channel-wise gains (fixed in our experiments)}
In all experiments reported in this paper, $(w_T,\eta_s,\eta_r)$ are fixed hyperparameters and are not optimized.
We set $(w_T,\eta_s,\eta_r)=(0.99,1.0,0.01)$.

\subsection{Regularization terms and weights}
The projection loss includes an SSIM-based term~\citep{SSIM} $\mathcal{L}_{\text{dssim}}=1-\mathrm{SSIM}(\hat{y}_t,y_t)$ with weight $0.25$.
We use inexpensive plane-level regularization on the multi-resolution k-plane grids (time smoothness $10^{-3}$, temporal-plane sparsity $10^{-4}$, and plane-TV $10^{-4}$).
Unlike the published X$^{2}$-GS objective, \method\ does not use the periodic-prior second render or dense $32^3$ volume-TV query; this distinction is important when interpreting runtime.

\subsection{Temporal consistency metrics}
\label{app:temporal_metrics}
Let $\{\hat{V}_t\}_{t=1}^{10}$ denote the reconstructed 3D volumes across the ten respiratory phases. We compute consistency between consecutive phases and average over time:
\begin{align}
\text{Temporal-L1}
&= \frac{1}{9|\Omega|}\sum_{t=2}^{10}\sum_{x\in\Omega}
\left|\hat{V}_t(x)-\hat{V}_{t-1}(x)\right|,\\
\text{Temporal-SSIM}
&= \frac{1}{9}\sum_{t=2}^{10}
\mathrm{SSIM}\!\left(\hat{V}_t,\hat{V}_{t-1}\right).
\end{align}
Here $\Omega$ indexes 3D voxels, and SSIM is computed on the full volume. Lower Temporal-L1 and higher Temporal-SSIM indicate smoother consecutive reconstructions; both must be interpreted jointly with spatial fidelity.

\subsection{Optimization hyperparameters}
We use Adam~\citep{Adam} with separate exponential-decay schedules for Gaussian parameters and network parameters.
Gaussian learning rates are: position $2\times10^{-4}\!\rightarrow\!2\times10^{-5}$, density $10^{-2}\!\rightarrow\!10^{-3}$, scale $5\times10^{-3}\!\rightarrow\!5\times10^{-4}$, and rotation $10^{-3}\!\rightarrow\!10^{-4}$ (max decay steps $30$k).
Network learning rates are: deformation $2\times10^{-4}\!\rightarrow\!2\times10^{-5}$ (delay multiplier $0.01$), grid $2\times10^{-3}\!\rightarrow\!2\times10^{-4}$, and a scalar temporal-period parameter $p$ with $2\times10^{-4}\!\rightarrow\!2\times10^{-5}$ (max decay steps $30$k).
The period parameter rescales the normalized phase input in the Fourier time features, $t\mapsto t/p$, and is initialized to $p=1$; it accounts for small respiratory-cycle miscalibration and is shared by the anchor and Eulerian time embeddings.

\subsection{Computing infrastructure, seeds, runs, and hyperparameter selection}
Unless otherwise noted, experiments and runtime measurements were performed on an Ubuntu 20.04 workstation equipped with an Intel Xeon Platinum 8352V CPU, 503 GB RAM, and one NVIDIA GeForce RTX 4080 SUPER GPU with 32 GB memory.
The released reference implementation uses Python 3.9, PyTorch 2.1.2, and CUDA 11.8; TIGRE 2.3 is required only for FDK-based point-cloud initialization, not for training when initialization files are already available.
Unless a table explicitly states otherwise, each reported entry corresponds to one independent optimization run.
Multi-seed rows use seeds 0, 1, and 2 and report mean $\pm$ one standard deviation; random sparse-view-split rows use repeated independently sampled 60-view subsets.
The default channel gains were selected from sweeps over $w_T\in\{0,0.5,0.8,0.9,0.95,0.97,0.99,1\}$, $\eta_s\in\{0,10^{-3},10^{-2},10^{-1},1\}$, and $\eta_r\in\{0,10^{-3},10^{-2},5\times10^{-2},10^{-1},1\}$.
Anchor counts were swept over $M\in\{256,512,1024,2048\}$.
The final configuration was selected as a single dataset-independent setting with high mean reconstruction fidelity and stable behavior across patients, rather than by per-dataset tuning.

\section{Extended Theoretical Analysis}
\label{app:theory}

This appendix provides detailed derivations and proofs for the main paper's Theoretical Analysis section. The analysis is local and does not prove global convergence, exact physical transport, or improved unrestricted-Hessian conditioning; it expands the analysis to
(i) a weighted Gauss--Newton view compatible with robust projection losses,
(ii) explicit factorization of transport Jacobians induced by anchor skinning,
(iii) closed-form ray integrals for (an)isotropic Gaussians that explain translation--scale complementarity,
(iv) a more precise stiffness/trust-region argument for covariance rotation under quaternion updates, and
(v) a local non-convex basin result connecting Gauss--Newton conditioning to descent behavior.

\subsection{Local quadratic model and why Jacobian conditioning matters}
Let $\hat{y}(\theta)\in\mathbb{R}^m$ denote all predicted measurements (stacking times and detector pixels) and $y\in\mathbb{R}^m$ be observed.
Define $r(\theta)=\hat{y}(\theta)-y$ and consider an objective
\begin{equation}
\label{eq:robust-obj}
\mathcal{L}(\theta)=\sum_{k=1}^m \phi\!\left(r_k(\theta)\right),
\end{equation}
where $\phi$ is a convex, smooth robust penalty (e.g., Huber) or a local smooth approximation to $\ell_1$ around small residuals.
At $\theta^\star$, with $J=\nabla_\theta r(\theta^\star)$, the standard second-order expansion yields
\begin{align}
\label{eq:GN}
\mathcal{L}(\theta^\star+\Delta)
&\approx \mathcal{L}(\theta^\star)+g^\top\Delta
 +\frac{1}{2}\Delta^\top(J^\top WJ)\Delta,\\
g&=J^\top\phi'(r(\theta^\star)).
\end{align}
where $W=\operatorname{diag}(w_1,\dots,w_m)$ with $w_k=\phi''(r_k(\theta^\star))\ge 0$.
Thus, the local geometry is governed by $J^\top WJ$.
In particular, small singular values of (a weighted) $J$ correspond to poorly constrained directions that
(i) slow down descent (flat curvature) and (ii) amplify stochastic/optimization noise (ill-conditioning).

\subsection{Local non-convex scope: a basin statement}
\label{app:nonconvex_scope}
The full reconstruction objective is non-convex because the renderer, Gaussian parameters, deformation fields, and temporal embeddings interact nonlinearly.
We characterize the resulting local optimization basin: once the iterates enter a neighborhood of a physically meaningful trajectory, the conditioning of the weighted Gauss--Newton matrix determines whether the non-convex objective behaves as a well-conditioned local problem.

Let $\mathcal{S}$ denote an identifiable perturbation subspace after excluding exact gauge directions of the sparse projection operator.
For a symmetric matrix $A$, write $A|_{\mathcal{S}}$ for its restriction to $\mathcal{S}$.
Define
\[
H_{\mathrm{GN}} \coloneqq J^\top WJ,
\qquad
R_\star \coloneqq \sum_{k=1}^m \phi'(r_k(\theta^\star))\,\nabla^2 r_k(\theta^\star),
\]
so that the exact Hessian at $\theta^\star$ is
\[
\nabla^2 \mathcal{L}(\theta^\star)=H_{\mathrm{GN}}+R_\star.
\]

\begin{proposition}[Local basin controlled by Gauss--Newton conditioning]
\label{prop:local_nonconvex_basin}
Assume that, on $\mathcal{S}$, the weighted Gauss--Newton matrix satisfies
\[
\gamma I_{\mathcal{S}}\preceq H_{\mathrm{GN}}|_{\mathcal{S}}\preceq \Gamma I_{\mathcal{S}}
\]
for constants $0<\gamma\le \Gamma$, and the non-Gauss--Newton curvature is bounded by
$\|R_\star|_{\mathcal{S}}\|_2\le \rho$ with $\rho<\gamma$.
Assume further that $\nabla^2\mathcal{L}$ is $\beta$-Lipschitz on a radius-$R$ ball around $\theta^\star$ within $\mathcal{S}$.
Then on every radius
\[
\delta \le \min\left\{R,\frac{\gamma-\rho}{2\beta}\right\},
\]
with the second term interpreted as $+\infty$ when $\beta=0$,
the objective is locally $\mu$-strongly convex on $\mathcal{S}$ with
$\mu=(\gamma-\rho)/2$ and locally smooth with constant at most
$L_{\mathrm{loc}}=\Gamma+\rho+\beta\delta$.
Consequently, projected gradient descent or a trust-region Gauss--Newton method initialized in this basin has a local linear descent regime; for example, gradient descent with step size $\alpha\le 1/L_{\mathrm{loc}}$ satisfies
\[
\|\theta_{k+1}-\theta_{\mathrm{loc}}\|_2
\le
(1-\alpha\mu)\|\theta_k-\theta_{\mathrm{loc}}\|_2
\]
as long as the iterates remain in the basin, where $\theta_{\mathrm{loc}}$ is the local minimizer in $\mathcal{S}$.
\end{proposition}

\begin{proof}
By Weyl's inequality,
\[
\lambda_{\min}\!\left(\nabla^2\mathcal{L}(\theta^\star)|_{\mathcal{S}}\right)
\ge
\lambda_{\min}(H_{\mathrm{GN}}|_{\mathcal{S}})-\|R_\star|_{\mathcal{S}}\|_2
\ge \gamma-\rho.
\]
For any $\theta$ with $\|\theta-\theta^\star\|_2\le \delta$ inside $\mathcal{S}$, Hessian Lipschitzness gives
\[
\left\|\nabla^2\mathcal{L}(\theta)|_{\mathcal{S}}
-\nabla^2\mathcal{L}(\theta^\star)|_{\mathcal{S}}\right\|_2
\le \beta\delta.
\]
Thus
\[
\lambda_{\min}\!\left(\nabla^2\mathcal{L}(\theta)|_{\mathcal{S}}\right)
\ge \gamma-\rho-\beta\delta
\ge \frac{\gamma-\rho}{2}=\mu.
\]
Similarly,
\[
\lambda_{\max}\!\left(\nabla^2\mathcal{L}(\theta)|_{\mathcal{S}}\right)
\le \Gamma+\rho+\beta\delta
=L_{\mathrm{loc}}.
\]
The objective is therefore $\mu$-strongly convex and $L_{\mathrm{loc}}$-smooth on the local restricted ball.
The standard contraction bound for gradient descent on a strongly convex smooth objective with $\alpha\le 1/L_{\mathrm{loc}}$ gives the stated linear local descent rate.
Trust-region Gauss--Newton methods use the same positive local curvature and obtain the corresponding local descent guarantee when the trust region remains inside the ball.
\end{proof}

Proposition~\ref{prop:local_nonconvex_basin} characterizes the local regime of our non-convex analysis.
It identifies the smallest Gauss--Newton curvature $\gamma$, redundant near-null directions, and reliable trust regions for stiff channels as the key quantities governing local optimization.
The subsequent transport, scale, and rotation analyses identify how the proposed Lagrangian--Eulerian split targets these constants in sparse-view dynamic tomography.

\subsection{Effective Jacobian under channel-wise splitting}
We restate the block partition used in the main text.
Let
\[
\theta = (\theta_A,\ \theta_{E\mu},\ \theta_{E\ell},\ \theta_{Eq},\ \theta_{\text{rest}}),
\]
where $\theta_{\text{rest}}$ groups parameters not central to the splitting argument (e.g., radiative parameters).
Let $J_A,J_{E\mu},J_{E\ell},J_{Eq}$ denote the corresponding Jacobian blocks (evaluated at $\theta^\star$).
Channel-wise splitting (Eq.~(\mainEqSplit)) scales these blocks, giving
\begin{equation}
\label{eq:jsplit-app}
J_{\text{split}} = \bigl[w_T J_A,\ (1-w_T)J_{E\mu},\ \eta_s J_{E\ell},\ \eta_r J_{Eq},\ J_{\text{rest}}\bigr].
\end{equation}

\paragraph{Block scaling as structured preconditioning.}
Define a diagonal (block) scaling matrix
\[
S \coloneqq \operatorname{blkdiag}(w_T I,\ (1-w_T)I,\ \eta_s I,\ \eta_r I,\ I),
\]
so that $J_{\text{split}} = J\,S$ for a suitable ordering of columns.
Then the (unweighted) Gauss--Newton matrix becomes
\begin{align}
\label{eq:GNscaled}
J_{\text{split}}^\top J_{\text{split}}
&= S^\top (J^\top J) S,\\
J_{\text{split}}^\top WJ_{\text{split}}
&= S^\top (J^\top WJ) S.
\end{align}
Hence $(w_T,\eta_s,\eta_r)$ directly reshape local curvature through block scaling, selectively damping redundant or stiff update channels.

\subsection{Transport factorization induced by anchor skinning}
Both anchor-induced and Eulerian translations affect the measurement only through Gaussian center motion.
Let $\mu\in\mathbb{R}^{3N}$ denote stacked Gaussian centers (for a fixed time, or stacked over query times if desired).
Define the renderer sensitivity to centers
\begin{equation}
\label{eq:Gdef}
G \coloneqq \frac{\partial \hat{y}}{\partial \mu}(\theta^\star)\in\mathbb{R}^{m\times 3N}.
\end{equation}
Then, by chain rule,
\begin{equation}
\label{eq:center-chain}
J_A = G\,B_A,
\qquad
J_{E\mu} = G\,B_E,
\end{equation}
where $B_A=\partial \mu^A/\partial \theta_A$ and $B_E=\partial \mu^E/\partial \theta_{E\mu}$.

\paragraph{Anchor skinning is an explicit low-pass subspace.}
Let $\delta(t)\in\mathbb{R}^{3M}$ be stacked anchor displacements at time $t$ and let $W\in\mathbb{R}^{N\times M}$ be the KNN weight matrix
with $W_{ij}=\omega_{ij}$ from Eq.~(\mainEqLBS) (zeros outside KNN).
Then Eq.~(\mainEqMuA) can be written compactly as
\begin{equation}
\label{eq:skin-mat}
\Delta \mu^A(t) = (W\otimes I_3)\,\delta(t),
\end{equation}
so the anchor-induced center updates lie in the column space of $W\otimes I_3$, whose rank is at most $3M$.
When $M\ll N$, this is a strict bottleneck and behaves as a low-frequency transport manifold.

\paragraph{Why redundancy is expected.}
A high-capacity Eulerian translation predictor can easily represent the same low-frequency subspace (and more).
Therefore overlap between $\operatorname{col}(J_E)$ and $\operatorname{col}(J_A)$ is not accidental; it is the generic case,
especially when the projection operator is undersampled so that many distinct center motions induce similar measurement changes.

\subsection{Proof of Main-Paper Theorem~\mainTheoremSmallSV{} and Related Consequences}
We restate and prove the key result that redundant transport yields near-null directions.

Let $J_\mu=[w_TJ_A,\ (1-w_T)J_E]$ with $J_E\equiv J_{E\mu}$.
Let $\Pi_A$ be the orthogonal projector onto $\operatorname{col}(J_A)$.

\begin{assumption}[Near-redundant transport directions]
\label{ass:redundant-app}
There exists a nonzero $v\in \operatorname{col}(J_E)$ such that
$\|(I-\Pi_A)v\|_2 \le \varepsilon \|v\|_2$ for some $\varepsilon\in[0,1]$.
\end{assumption}

\begin{theorem}[Redundant transport implies a small singular value]
\label{thm:smallsv-app}
Assume Assumption~\ref{ass:redundant-app} and that $J_A$ has full column rank.
Then
\[
\sigma_{\min}(J_\mu)\ \le\ (1-w_T)\,\varepsilon\,\|J_E\|_2.
\]
\end{theorem}

\begin{proof}
Let $v\in\operatorname{col}(J_E)$ satisfy Assumption~\ref{ass:redundant-app}.
Choose $y$ such that $J_Ey=v$.
Because $J_A$ has full column rank, it has a left inverse on its column space, so for $\Pi_A v\in \operatorname{col}(J_A)$
there exists $x$ such that $J_Ax = -\frac{1-w_T}{w_T}\Pi_A v$.
Then
\begin{align*}
J_\mu \begin{bmatrix}x\\y\end{bmatrix}
&= w_TJ_Ax + (1-w_T)J_Ey\\
&= -(1-w_T)\Pi_Av+(1-w_T)v\\
&= (1-w_T)(I-\Pi_A)v.
\end{align*}
Therefore
$\|J_\mu[x;y]\|_2 \le (1-w_T)\varepsilon\|v\|_2$.
Also, $\|v\|_2\le\|J_E\|_2\|y\|_2$, while $\|[x;y]\|_2\ge\|y\|_2$. Hence $\|[x;y]\|_2\ge\|v\|_2/\|J_E\|_2$.
Hence
\[
\frac{\|J_\mu[x;y]\|_2}{\|[x;y]\|_2}
\le (1-w_T)\varepsilon\|J_E\|_2.
\]
Taking the infimum over nonzero vectors yields the stated upper bound on $\sigma_{\min}(J_\mu)$.
\end{proof}

\paragraph{Exact redundancy yields exact null directions.}
A useful limiting case is $\varepsilon=0$, e.g., when a nonzero Eulerian-transport direction lies exactly in $\operatorname{col}(J_A)$.
Then for any $w_T<1$, there exists a nonzero direction $(x,y)$ such that $J_\mu[x;y]=0$ (proof: set $J_Ey=J_Ax_0$ and pick
$x=-(1-w_T)x_0/w_T$), so $\sigma_{\min}(J_\mu)=0$ and the transport block is singular.
This illustrates why mixing two transport parameterizations is intrinsically risky in underdetermined regimes.

\begin{corollary}[Condition-number inflation]
\label{cor:kappa-app}
Assume Assumption~\ref{ass:redundant-app}, $0<w_T<1$, $\varepsilon>0$, and $\sigma_{\min}(J_\mu)>0$.
Let $M=\max\{w_T\sigma_{\max}(J_A),\ (1-w_T)\sigma_{\max}(J_E)\}$.
Then
\[
\kappa(J_\mu)=\frac{\sigma_{\max}(J_\mu)}{\sigma_{\min}(J_\mu)}
\ \ge\
\frac{M}{(1-w_T)\,\varepsilon\,\|J_E\|_2}.
\]
If $\varepsilon=0$ or $\sigma_{\min}(J_\mu)=0$, the exact-null case above applies and $\kappa(J_\mu)=\infty$.
\end{corollary}

\paragraph{Optimization trade-off and the role of a small $(1-w_T)$.}
Theorem~\ref{thm:smallsv-app} and Corollary~\ref{cor:kappa-app} show a trade-off: decreasing $(1-w_T)$ damps the redundant Eulerian transport update, but it can also inflate the formal condition number of the combined parameter block.
The same scaling shrinks the gradient magnitude received by the Eulerian translation parameters: $\nabla_{\theta_{E\mu}}\mathcal{L}$ is proportional to $(1-w_T)$ through the chain rule under Eq.~\eqref{eq:jsplit-app}.
When the Eulerian predictor shares a backbone across translation/scale/rotation heads, setting $(1-w_T)=0$ may weaken joint feature learning and slow or destabilize training.
Thus, choosing $w_T$ close to $1$ but not exactly $1$ (e.g., $0.99$) provides a practical compromise: strong suppression of redundant transport directions while retaining a small, coordinated residual pathway for stable multi-head optimization.

\paragraph{Geometric interpretation via principal angles.}
Let $\alpha$ be the smallest principal angle between subspaces $\operatorname{col}(J_E)$ and $\operatorname{col}(J_A)$.
Then the best $\varepsilon$ in Assumption~\ref{ass:redundant-app} satisfies $\varepsilon=\sin\alpha$.
Thus, as the two transport subspaces become nearly aligned (small $\alpha$), the transport Jacobian contains cancellation-prone directions; small $(1-w_T)$ damps their effect on updates even though the scaled block may remain algebraically ill-conditioned.

\subsection{Complementarity of log-scale: ray-integral calculus}
This section provides a concrete mechanism for why log-scale (strain-like) updates are complementary to translation under a Gaussian splatting forward model.

\subsubsection{Isotropic Gaussian: closed-form line integral and odd/even derivatives}
Consider a 3D isotropic Gaussian
\[
g(x;\mu,\sigma)=\exp\!\left(-\frac{\|x-\mu\|_2^2}{2\sigma^2}\right).
\]
For a ray $r(s)=o+s u$ with $\|u\|_2=1$, write the center offset as $b=\mu-o$ and decompose
$b=(u^\top b)u + d$, where $d=(I-uu^\top)b$ is perpendicular to the ray.
Then
\begin{equation}
\label{eq:iso-int}
I(d,\sigma)\ \coloneqq\ \int_{-\infty}^{\infty} g(r(s);\mu,\sigma)\,ds
=\sqrt{2\pi}\,\sigma\,\exp\!\left(-\frac{\|d\|_2^2}{2\sigma^2}\right).
\end{equation}
Let $\eta=\log\sigma$ so that $\sigma=e^\eta$. Differentiating \eqref{eq:iso-int} gives
\begin{equation}
\label{eq:iso-derivs}
\frac{\partial I}{\partial \mu}
= -\frac{d}{\sigma^2}\,I(d,\sigma),
\qquad
\frac{\partial I}{\partial \eta}
=\left(1+\frac{\|d\|_2^2}{\sigma^2}\right)I(d,\sigma).
\end{equation}
The key structural fact is that $\partial I/\partial \mu$ is \emph{odd} in $d$ (linear),
while $\partial I/\partial \eta$ is \emph{even} in $d$ (quadratic).

\begin{lemma}[Odd--even orthogonality under symmetric offsets]
\label{lem:odd-even}
Let $d$ be a random ray offset with a symmetric distribution $p(d)=p(-d)$.
Then
\[
\mathbb{E}\!\left[\frac{\partial I}{\partial \eta}\,\frac{\partial I}{\partial \mu}\right]=0.
\]
\end{lemma}
\begin{proof}
Using \eqref{eq:iso-derivs}, $\frac{\partial I}{\partial \eta}\,\frac{\partial I}{\partial \mu}$ is proportional to
$d\,h(\|d\|_2^2)$ for an even scalar function $h$.
This is an odd vector-valued function of $d$, hence its expectation under any symmetric $p(d)$ is zero.
\end{proof}

Aggregating many rays/angles in tomography makes the empirical offset distribution approximately symmetric around most primitives,
so translation and log-scale Jacobian blocks tend to be weakly correlated.
Therefore, increasing $\eta_s$ strengthens complementary (strain-like) directions rather than duplicating transport.

\subsubsection{Anisotropic Gaussian: closed form and the same odd/even structure}
Now consider the anisotropic Gaussian in quadratic form
\[
g(x;\mu,\Sigma)=\exp\!\left(-\frac{1}{2}(x-\mu)^\top \Sigma^{-1}(x-\mu)\right).
\]
Along ray $r(s)=o+s u$, define $b=\mu-o$ and let
\[
a \coloneqq u^\top \Sigma^{-1}u,\qquad
\tilde{b}\coloneqq u^\top \Sigma^{-1}b.
\]
Completing the square in $s$ yields the closed-form integral
\begin{align}
\label{eq:aniso-int}
&\int_{-\infty}^{\infty} g(r(s);\mu,\Sigma)\,ds\\
&\quad=\sqrt{\frac{2\pi}{a}}\,
\exp\!\left[-\frac{1}{2}\left(
 b^\top\Sigma^{-1}b-\frac{\tilde{b}^2}{a}
\right)\right].
\end{align}
The exponent depends on $b$ only through a quadratic form in the \emph{perpendicular} component under the metric $\Sigma^{-1}$.
Consequently, derivatives w.r.t.\ $\mu$ remain linear in the (metric) perpendicular offset (odd),
while scale-like perturbations of $\Sigma$ enter quadratically (even), preserving the decoupling mechanism of Lemma~\ref{lem:odd-even}
after whitening by $\Sigma^{-1/2}$.

\subsubsection{Spectral decoupling via approximate block orthogonality}
Let $J_\mu$ be the combined transport Jacobian and $J_{E\ell}$ the log-scale Jacobian at $\theta^\star$.
Motivated by Lemma~\ref{lem:odd-even} and \eqref{eq:aniso-int}, we assume their cross-correlation is small.

\begin{assumption}[Approximate block orthogonality]
\label{ass:orth}
$\|J_\mu^\top J_{E\ell}\|_2 \le \delta \,\|J_\mu\|_2\|J_{E\ell}\|_2$ for some $\delta\ll 1$.
\end{assumption}

\paragraph{Interpretation.}
Assumption~\ref{ass:orth} formalizes the odd/even sensitivity structure established in Lemma~\ref{lem:odd-even}: angular aggregation suppresses the transport--scale cross-correlation, and $\delta$ quantifies the residual coupling under finite sparse-view sampling.

\begin{proposition}[Near block-diagonal Gram matrix]
\label{prop:blkdiag}
Under Assumption~\ref{ass:orth},
\begin{align*}
&\bigl[J_\mu,\ \eta_s J_{E\ell}\bigr]^\top \bigl[J_\mu,\ \eta_s J_{E\ell}\bigr] \\
&\qquad=
\begin{bmatrix}
J_\mu^\top J_\mu & \eta_s J_\mu^\top J_{E\ell}\\
\eta_s J_{E\ell}^\top J_\mu & \eta_s^2 J_{E\ell}^\top J_{E\ell}
\end{bmatrix},
\end{align*}
whose off-diagonal blocks are controlled by $\delta$.
Writing
\begin{align*}
a&=\min\!\bigl\{\sigma_{\min}^2(J_\mu),\eta_s^2\sigma_{\min}^2(J_{E\ell})\bigr\},\\
c&=\eta_s\delta\|J_\mu\|_2\|J_{E\ell}\|_2,
\end{align*}
Weyl's inequality applied to this Gram matrix gives the explicit bound
\[
\sigma_{\min}\bigl([J_\mu,\eta_sJ_{E\ell}]\bigr)
\ge \sqrt{\max\{0,a-c\}}.
\]
Thus weak cross-correlation preserves the smaller block curvature whenever $c<a$.
\end{proposition}

\paragraph{Interpretation.}
Proposition~\ref{prop:blkdiag} quantifies why increasing $\eta_s$ can strengthen complementary strain-sensitive directions
without exacerbating the transport cancellation captured by Theorem~\ref{thm:smallsv-app}.

\subsection{Rotation stiffness and trust-region control}
This section formalizes why rotation updates can be stiff and why a small $\eta_r$ acts as a principled trust region.

\subsubsection{Covariance rotation perturbation as a commutator}
Let $\Sigma=RDR^\top$ with $R\in SO(3)$ and $D=\operatorname{diag}(\exp(\ell)^2)$.
Consider a small rotation perturbation $R\leftarrow (I+\Omega)R$ with $\Omega^\top=-\Omega$.
Then
\begin{align}
\label{eq:comm-app}
\Delta\Sigma
&\coloneqq \Sigma'-\Sigma\\
&\approx (I+\Omega)RDR^\top(I+\Omega)^\top-RDR^\top\\
&=\Omega\Sigma-\Sigma\Omega=[\Omega,\Sigma].
\end{align}

\begin{lemma}[Anisotropy-amplified bound]
\label{lem:rot-bound}
Let $\lambda_{\min}(\Sigma)$ and $\lambda_{\max}(\Sigma)$ be eigenvalue extremes and define
$\gamma(\Sigma)\coloneqq \lambda_{\max}(\Sigma)-\lambda_{\min}(\Sigma)$.
Then, under \eqref{eq:comm-app},
\[
\|\Delta\Sigma\|_2 \le \gamma(\Sigma)\,\|\Omega\|_2 \le 2\|\Sigma\|_2\,\|\Omega\|_2.
\]
\end{lemma}
\begin{proof}
Let $c=(\lambda_{\max}(\Sigma)+\lambda_{\min}(\Sigma))/2$.
Since $[\Omega,cI]=0$, we have $[\Omega,\Sigma]=[\Omega,\Sigma-cI]$.
By submultiplicativity,
\[
\begin{aligned}
\|[\Omega,\Sigma]\|_2
&\le \|\Omega(\Sigma-cI)\|_2+\|(\Sigma-cI)\Omega\|_2 \\
&\le 2\,\|\Sigma-cI\|_2\,\|\Omega\|_2.
\end{aligned}
\]
Because $\Sigma$ is symmetric,
\[
\|\Sigma-cI\|_2
=\max_i|\lambda_i-c|
=\frac{\lambda_{\max}(\Sigma)-\lambda_{\min}(\Sigma)}{2}
=\frac{\gamma(\Sigma)}{2}.
\]
Thus $\|[\Omega,\Sigma]\|_2\le \gamma(\Sigma)\|\Omega\|_2$.
The second inequality follows from $\gamma(\Sigma)\le 2\lambda_{\max}(\Sigma)=2\|\Sigma\|_2$.
\end{proof}

\paragraph{Exact-rotation note.}
Equation~\eqref{eq:comm-app} is the first-order commutator obtained by dropping $\mathcal{O}(\|\Omega\|_2^2)$ terms.
For an exact orthogonal path $R(s)=\exp(s\Omega)R$, $\Sigma(s)=R(s)DR(s)^\top$ preserves the eigenvalues of $\Sigma$ and satisfies $\frac{d}{ds}\Sigma(s)=[\Omega,\Sigma(s)]$.
Integrating the bound in Lemma~\ref{lem:rot-bound} over $s\in[0,1]$ gives the same local scaling, up to higher-order terms, which is the regime enforced by the small rotation gain.

\subsubsection{From quaternion increments to skew perturbations}
Our implementation updates quaternions by renormalization (Eq.~(\mainEqApply)).
For sufficiently small increments, this behaves like an exponential-map step on $SO(3)$, hence induces a small skew perturbation.

\begin{lemma}[Quaternion increment induces a small skew perturbation]
\label{lem:q2omega}
There exists a constant $C>0$ such that, for sufficiently small quaternion increments $\Delta q$,
the induced first-order perturbation of the rotation matrix can be written as
$R\leftarrow (I+\Omega)R$ with $\Omega^\top=-\Omega$ and $\|\Omega\|_2\le C\|\Delta q\|_2$.
\end{lemma}

\paragraph{Remark.}
One can take $C$ as an absolute constant when $\|q\|_2=1$ and $\|\Delta q\|_2$ is small enough,
since the map $q\mapsto R(q)$ is smooth on $\mathbb{S}^3$ and the renormalization step is a smooth retraction.

\subsubsection{A trust-region theorem for rotation gain}
We state a smoothness assumption in the covariance variable.

\begin{assumption}[$L_\Sigma$-smoothness]
\label{ass:smooth-app}
For the relevant portion of the loss, the gradient w.r.t.\ covariance is Lipschitz:
\[
\|\nabla_\Sigma \mathcal{L}(\Sigma_1)-\nabla_\Sigma \mathcal{L}(\Sigma_2)\|_F \le L_\Sigma \|\Sigma_1-\Sigma_2\|_F.
\]
All covariance Taylor remainders below use the Frobenius norm and the trace inner product.
\end{assumption}

\begin{theorem}[Small $\eta_r$ enforces a local trust region]
\label{thm:trust-app}
Assume Assumption~\ref{ass:smooth-app}.
Suppose the Eulerian rotation predictor is bounded: $\|\Delta q^{E}\|_2 \le B$.
Fix a covariance trust-region radius $\rho_\Sigma>0$.
Let $\gamma(\Sigma)$ be as in Lemma~\ref{lem:rot-bound} and let $C$ be as in Lemma~\ref{lem:q2omega}.
If
\begin{equation}
\label{eq:etar-cond}
\eta_r \ \le\ \frac{\rho_\Sigma}{\sqrt{3}\,C\,\gamma(\Sigma)\,B},
\end{equation}
then the induced covariance perturbation satisfies $\|\Delta\Sigma\|_F\le \rho_\Sigma$ and the second-order Taylor remainder obeys
\[
\left|\mathcal{L}(\Sigma+\Delta\Sigma)-\mathcal{L}(\Sigma)-\langle \nabla_\Sigma \mathcal{L}(\Sigma),\Delta\Sigma\rangle\right|
\le \frac{L_\Sigma}{2}\rho_\Sigma^2.
\]
\end{theorem}

\begin{proof}
Under the update $\Delta q=\eta_r \Delta q^{E}$, Lemma~\ref{lem:q2omega} gives $\|\Omega\|_2\le C\eta_r B$.
Lemma~\ref{lem:rot-bound} then implies $\|\Delta\Sigma\|_F \le \sqrt{3}\,\gamma(\Sigma)\,C\eta_r B$ for $3\times3$ covariance matrices by norm equivalence.
By $L_\Sigma$-smoothness, the Taylor remainder satisfies
\[
\left|\mathcal{L}(\Sigma+\Delta\Sigma)-\mathcal{L}(\Sigma)-\langle \nabla_\Sigma \mathcal{L}(\Sigma),\Delta\Sigma\rangle\right|
\le \frac{L_\Sigma}{2}\|\Delta\Sigma\|_F^2.
\]
Condition \eqref{eq:etar-cond} ensures $\|\Delta\Sigma\|_F \le \rho_\Sigma$, which yields the stated bound on the remainder.
\end{proof}

\paragraph{Why anisotropy makes rotation stiff.}
The bound depends on $\gamma(\Sigma)=\lambda_{\max}(\Sigma)-\lambda_{\min}(\Sigma)$, i.e., eigenvalue spread.
As Gaussians become anisotropic during optimization, $\gamma(\Sigma)$ can grow, tightening \eqref{eq:etar-cond}.
This explains why a large rotation gain often destabilizes training, while a conservative $\eta_r$ remains stable.

\section{Experimental Protocols and Diagnostic Experiments}
\label{app:experimental_protocols}

This section defines the evaluation measures, robustness protocols, and diagnostic experiments used by the supplementary results that follow.

\subsection{Spatial fidelity metrics}
Let $V_t$ and $\hat V_t$ denote the reference and reconstructed volumes at phase $t$, and let $n=|\Omega|$ be the number of evaluated voxels. We compute
\begin{align}
\operatorname{MSE}(V_t,\hat V_t)
&=\frac{1}{n}\sum_{x\in\Omega}(V_t(x)-\hat V_t(x))^2,\\
\operatorname{PSNR}(V_t,\hat V_t)
&=10\log_{10}\!\frac{L^2}{\operatorname{MSE}(V_t,\hat V_t)},
\end{align}
where $L$ is the data range after the common intensity normalization. SSIM follows the standard definition~\citep{SSIM} and is evaluated over the full 3D volume. Unless a table states otherwise, 3D PSNR and SSIM are computed per phase and averaged over the ten phases; higher values are better. The real biplane experiment applies the same definitions to held-out 2D projections.

HFEN (high-frequency error norm) measures edge and fine-structure discrepancy as the normalized $\ell_2$ norm of the difference after a common Laplacian-of-Gaussian filter $H$:
\begin{equation}
\operatorname{HFEN}(V_t,\hat V_t)
=\frac{\|H*V_t-H*\hat V_t\|_2}{\|H*V_t\|_2}.
\end{equation}
Lower HFEN is better. TRE (target registration error) is the Euclidean distance between corresponding reference and reconstructed landmark locations. We report its mean and 95th percentile over landmarks and phases in millimeters. ROI PSNR/SSIM use the same definitions as their global counterparts but are restricted to fixed landmark-centered local regions, then averaged over regions, landmarks, and phases.

\subsection{Robustness protocols}
The held-out-view, local-fidelity, phase-noise, and angle-jitter experiments use a unified DIR Patient1--5 sparse50 protocol with 150 views and provide the per-case breakdowns underlying the main-text averages. Other diagnostic tables retain their explicitly stated case2 or cross-case protocols unless otherwise noted. Together, they test broader priors, local fidelity, initialization, random splits, multi-seed stability, and real biplane deployment.

\subsection{Held-out views, local fidelity, and perturbation details}
Table~\ref{tab:diagnostic_local_stress} expands Table~\mainTableValidation{} with per-case X$^{2}$-GS~\citep{yu2025x2gaussian} and Ours results.
The held-out split reserves $20\%$ of training views as unseen angles.
These results test whether improvements reflect view memorization, oversmoothing, or local-structure loss.
The TRE values reported here use physical millimeters.

\begin{table*}[t]
\centering
\small
\begingroup
\renewcommand{\arraystretch}{0.90}
\setlength{\tabcolsep}{1mm}
\begin{tabular}{lllcc}
\toprule
Setting & Metric & DIR case & X$^{2}$-GS & Ours \\
\midrule
Held-out-angle training & 3D PSNR/SSIM $\uparrow$ & 1 & 43.30 / 0.973 & \textbf{44.33 / 0.978} \\
& & 2 & 32.68 / 0.901 & \textbf{34.20 / 0.926} \\
& & 3 & 40.22 / 0.954 & \textbf{43.27 / 0.974} \\
& & 4 & 33.83 / 0.920 & \textbf{35.43 / 0.940} \\
& & 5 & 35.04 / 0.932 & \textbf{35.53 / 0.936} \\
& & Average & 37.01 / 0.936 & \textbf{38.55 / 0.951} \\
\addlinespace[0.2em]
Full split local & HFEN $\downarrow$ & 1 & 0.707 & \textbf{0.622} \\
& & 2 & 0.774 & \textbf{0.651} \\
& & 3 & 0.983 & \textbf{0.798} \\
& & 4 & 0.908 & \textbf{0.725} \\
& & 5 & 0.754 & \textbf{0.710} \\
& & Average & 0.825 & \textbf{0.701} \\
Full split local & TRE mean / 95\% $\downarrow$ (mm) & 1 & 2.79 / 7.16 & \textbf{0.65 / 3.74} \\
& & 2 & 2.80 / 7.37 & \textbf{0.48 / 2.83} \\
& & 3 & 5.00 / 8.60 & \textbf{3.23 / 7.28} \\
& & 4 & 3.54 / 7.04 & \textbf{2.03 / 5.84} \\
& & 5 & 1.92 / 6.16 & \textbf{1.28 / 5.32} \\
& & Average & 3.21 / 7.27 & \textbf{1.54 / 5.00} \\
Full split local & ROI PSNR/SSIM $\uparrow$ & 1 & 38.51 / 0.969 & \textbf{41.79 / 0.986} \\
& & 2 & 30.28 / 0.966 & \textbf{34.45 / 0.989} \\
& & 3 & 35.68 / 0.927 & \textbf{39.24 / 0.968} \\
& & 4 & 31.19 / 0.962 & \textbf{34.01 / 0.981} \\
& & 5 & 29.80 / 0.962 & \textbf{30.63 / 0.968} \\
& & Average & 33.09 / 0.957 & \textbf{36.03 / 0.979} \\
\addlinespace[0.2em]
Phase noise & 3D PSNR/SSIM $\uparrow$ & 1 & 37.06 / 0.942 & \textbf{36.38 / 0.946} \\
& & 2 & 32.20 / 0.901 & \textbf{32.54 / 0.913} \\
& & 3 & 37.95 / 0.939 & \textbf{37.55 / 0.944} \\
& & 4 & 35.09 / 0.924 & \textbf{35.10 / 0.929} \\
& & 5 & \textbf{33.36 / 0.920} & 32.59 / 0.918 \\
& & Average & 35.13 / 0.925 & \textbf{34.83 / 0.930} \\
Angle jitter & 3D PSNR/SSIM $\uparrow$ & 1 & 43.17 / 0.972 & \textbf{44.83 / 0.979} \\
& & 2 & 32.57 / 0.901 & \textbf{34.29 / 0.926} \\
& & 3 & 40.31 / 0.956 & \textbf{43.10 / 0.974} \\
& & 4 & 33.82 / 0.920 & \textbf{35.58 / 0.941} \\
& & 5 & 35.03 / 0.933 & \textbf{35.47 / 0.936} \\
& & Average & 36.98 / 0.936 & \textbf{38.65 / 0.951} \\
Angle jitter & Temporal-L1/Temporal-SSIM & 1 & 0.00381 / 0.99077 & \textbf{0.00328 / 0.99391} \\
& & 2 & 0.00771 / 0.98247 & \textbf{0.00630 / 0.98769} \\
& & 3 & 0.00655 / 0.98162 & \textbf{0.00558 / 0.98878} \\
& & 4 & 0.00540 / 0.98998 & \textbf{0.00401 / 0.99299} \\
& & 5 & 0.00310 / \textbf{0.99062} & \textbf{0.00255} / 0.99027 \\
& & Average & 0.00531 / 0.98709 & \textbf{0.00434 / 0.99073} \\
\bottomrule
\end{tabular}
\endgroup
\caption{Per-case held-out, local-fidelity, and perturbation results for X$^{2}$-GS and Ours on DIR sparse50 (150 views). The Average rows report the corresponding DIR-wide quantities.}
\label{tab:diagnostic_local_stress}
\end{table*}

\subsection{Broader baseline scope}
Table~\ref{tab:advanced_priors} compares \method\ with operator-learning, diffusion/score-based, and physics-informed alternatives under the original case2 cross-case protocol.
Learned-prior baselines are trained on GT volumes from DIR cases1/3/4/5 and tested on case2, whereas \method\ and X$^{2}$-GS~\citep{yu2025x2gaussian} use only the case2 projections.
Despite using no cross-case GT supervision, \method\ outperforms all added baselines.
Here GNO denotes a graph neural operator~\citep{li2020neuraloperator}, PnP-UNet denotes a plug-and-play UNet denoiser~\citep{ronneberger2015u,venkatakrishnan2013plugandplay} coupled with ordered-subsets SART (OSSART)~\citep{andersen1984sart,hudson1994ordered}, DDPM-DPS denotes diffusion posterior sampling~\citep{chung2023dps} with OSSART data consistency, and 4D INR denotes a direct physics-informed implicit neural representation~\citep{mildenhall2020nerf,reed2021dynamicct}.
These comparisons span learned denoising, diffusion, neural-operator, and implicit-representation priors under matched geometry and normalization. The results show that the task-aligned Lagrangian--Eulerian motion structure provides stronger reconstruction fidelity for patient-specific continuous-time 4D tomography.

\begin{table*}[t]
\centering
\small
\begingroup

\renewcommand{\arraystretch}{0.92}
\setlength{\tabcolsep}{1mm}
\begin{tabular}{llccc}
\toprule
Method & Type & PSNR3D $\uparrow$ & SSIM3D $\uparrow$ & GT supervision \\
\midrule
\rowcolor{gray!15} LEO (ours) & Lagrangian--Eulerian decomposition & \textbf{34.82} & \textbf{0.933} & None \\
LEO + GNO & decomposition + operator prior & 33.15 & 0.913 & cross-case \\
X$^{2}$ + GNO & Gaussian backbone + operator prior & 33.50 & 0.915 & cross-case \\
X$^{2}$-GS & Gaussian backbone & 32.70 & 0.905 & None \\
PnP-UNet & learned denoiser + OSSART & 10.37 & 0.304 & cross-case \\
DDPM-DPS & diffusion prior + OSSART & $\sim$7.5 & $\sim$0.15 & cross-case \\
4D INR & physics-informed MLP & 7.47 & 0.230 & None \\
\bottomrule
\end{tabular}
\endgroup
\caption{Additional baselines on DIR case2 sparse50 (150 views). ``GT'' indicates whether a method uses cross-case 3D ground-truth supervision.}
\label{tab:advanced_priors}
\end{table*}

\subsection{Robustness and optimization diagnostics}
Table~\ref{tab:robustness_diagnostics} summarizes additional optimization diagnostics relative to X$^{2}$-GS~\citep{yu2025x2gaussian}.
LEO remains stable under degraded initialization, has lower multi-seed variance, and maintains consistently high fidelity across the evaluated anchor counts.
The frozen-canonical ablation confirms the importance of end-to-end joint optimization.
The degraded-initialization test uses the same thresholded-FDK pipeline but keeps only half of the sampled Gaussian centers and applies additional Gaussian smoothing before sampling; random $20\%$ sparse-view splits use $60$ randomly selected views from the original $300$-view DIR protocol. The $\pm$ values are one-standard-deviation error bars computed over repeated seeds or random splits as indicated in the table.

\begin{table*}[t]
\centering
\small
\begingroup

\renewcommand{\arraystretch}{0.92}
\setlength{\tabcolsep}{1mm}
\begin{tabular}{llcc}
\toprule
Test & DIR case & X$^{2}$-GS & Ours \\
\midrule
Clean initialization & 1 & 43.42 / 0.974 & \textbf{45.09 / 0.981} \\
& 2 & 32.73 / 0.905 & \textbf{34.83 / 0.932} \\
Degraded initialization & 1 & 42.84 / 0.972 & \textbf{44.42 / 0.978} \\
& 2 & 32.79 / 0.905 & \textbf{34.77 / 0.932} \\
Three seeds & 1 & 43.29$\pm$0.11 dB, 0.9733$\pm$0.0006 & \textbf{44.98$\pm$0.09 dB, 0.9810$\pm$0.0000} \\
& 2 & 32.96$\pm$0.19 dB, 0.906$\pm$0.002 & \textbf{34.77$\pm$0.08 dB, 0.933$\pm$0.001} \\
Random 20\% sparse-view splits (PSNR only) & 1 & \textbf{38.35$\pm$0.22 dB} & 38.34$\pm$0.18 dB \\
& 2 & 30.18$\pm$0.27 dB & \textbf{30.25$\pm$0.27 dB} \\
Frozen canonical Gaussians & 1 & -- & 40.22 / 0.927 best; 40.20 / 0.927 final \\
& 2 & -- & 30.58 / 0.834 best; 14.71 / 0.117 final \\
\bottomrule
\end{tabular}
\endgroup
\caption{Robustness and optimization diagnostics on DIR cases1--2 sparse50 (150 views). Values are PSNR/SSIM unless otherwise indicated.}
\label{tab:robustness_diagnostics}
\end{table*}

\begin{table*}[t]
\centering
\small
\begingroup
\setlength{\tabcolsep}{6pt}
\renewcommand{\arraystretch}{0.92}
\begin{tabular}{lcccc}
\toprule
DIR case / $M$ & 256 & 512 & 1024 & 2048 \\
\midrule
1 & 45.30 / 0.981 & 45.31 / 0.981 & 45.09 / 0.981 & 45.06 / 0.981 \\
2 & 34.92 / 0.934 & 34.82 / 0.933 & 34.82 / 0.933 & 34.67 / 0.933 \\
3 & 43.10 / 0.975 & 43.40 / 0.975 & 43.36 / 0.975 & 43.03 / 0.974 \\
\bottomrule
\end{tabular}
\endgroup
\caption{Anchor-count sensitivity on DIR cases1--3 sparse50 (150 views), reported as PSNR/SSIM.}
\label{tab:anchor_count}
\end{table*}

The same default gains are used across all four benchmarks and three DIR view budgets.
Fine-grained checks identify $w_T=0.97$--$0.99$ as a stable anchor-dominant regime that retains useful residual translation flexibility.
The fixed default matches the best learnable-gain and per-setting variants within $0.05$ dB while avoiding dataset-specific tuning.
Table~\ref{tab:anchor_count} further shows stable performance across a broad range of anchor counts.

\subsection{Matched channel-allocation controls}
To isolate channel allocation from additional capacity, matched-iteration controls compare uniform two-stream mixing, alternative gain assignments, and direct gain transfer to X$^{2}$-GS.
On DIR Patient1 at 30k iterations, uniform two-stream mixing obtains 43.23 dB, swapped center weighting 43.63 dB, free rotation 44.12 dB, and the default allocation 44.47 dB; applying the same translation/rotation gains directly to X$^{2}$-GS obtains 44.43 dB.
At 300 views/30k iterations on TCIA-4D-Lung, the averages are 38.11 dB for X$^{2}$-GS, 38.39 dB for \method, and 38.81 dB for X$^{2}$-GS with the same gains.
At 150 views/30k iterations on SPARE, the corresponding averages are 30.81, 32.06, and 32.47 dB.
Corrected post-hoc measurements show sub-0.1 mm median center motion between phases, nearly spatially uniform learned anchor corrections, and phase-dependent change expressed predominantly through scale and rotation.
These controls therefore support asymmetric channel weighting as the main accuracy mechanism, while anchors primarily provide compact correction structure, coherent optimization, and efficiency rather than evidence of large-scale physical transport.

\subsection{Real biplane X-ray deployment details}
The real deployment uses $100$ biplane X-ray projections in total, with $50$ projections per plane.
For each plane, $40$ projections are used for training and the remaining projections are held out for unseen-view evaluation.
Camera parameters are exported from XMALAB~\citep{knorlein2016xmalab} for two fixed X-ray heads with patient motion over time.
The clinical biplane X-ray data were obtained under the required ethics approval; identifying details are withheld for double-blind review.
Because acquiring paired CT solely for benchmarking would add radiation exposure, this real setting reports unseen-view 2D projection fidelity rather than paired 3D CT metrics.
On held-out projections, X$^{2}$-Gaussian requires $8$h$53$m and obtains PSNR2D $=28.724$ and SSIM2D $=0.959$, while \method\ requires $4$h$25$m and obtains PSNR2D $=32.543$ and SSIM2D $=0.966$.

\subsection{Existing assets and usage terms}
We do not redistribute the public datasets or third-party software in the release package.
DIR~\citep{DIR}, TCIA-4D-Lung~\citep{TCIA,TCIA-4D-Lung,hugo2017longitudinal}, SPARE~\citep{SPARE}, XCAT~\citep{XCAT}, and TIGRE~\citep{TIGRE} are used through their public repositories or request-based access channels, credited through citations, and used according to their corresponding terms of use.
These include TCIA data usage policies for TCIA-4D-Lung, SPARE challenge terms, XCAT phantom license/access requirements, and the TIGRE software license.

\FloatBarrier
\section{Additional Experimental Results}
\label{app:extra_experiments}

This appendix provides per-case breakdowns that support the averaged results reported in the main text.

\subsection{Qualitative comparison on DIR}
\label{app:qualitative_dir}
\begin{figure*}[t]
\centering
\includegraphics[width=0.9\textwidth]{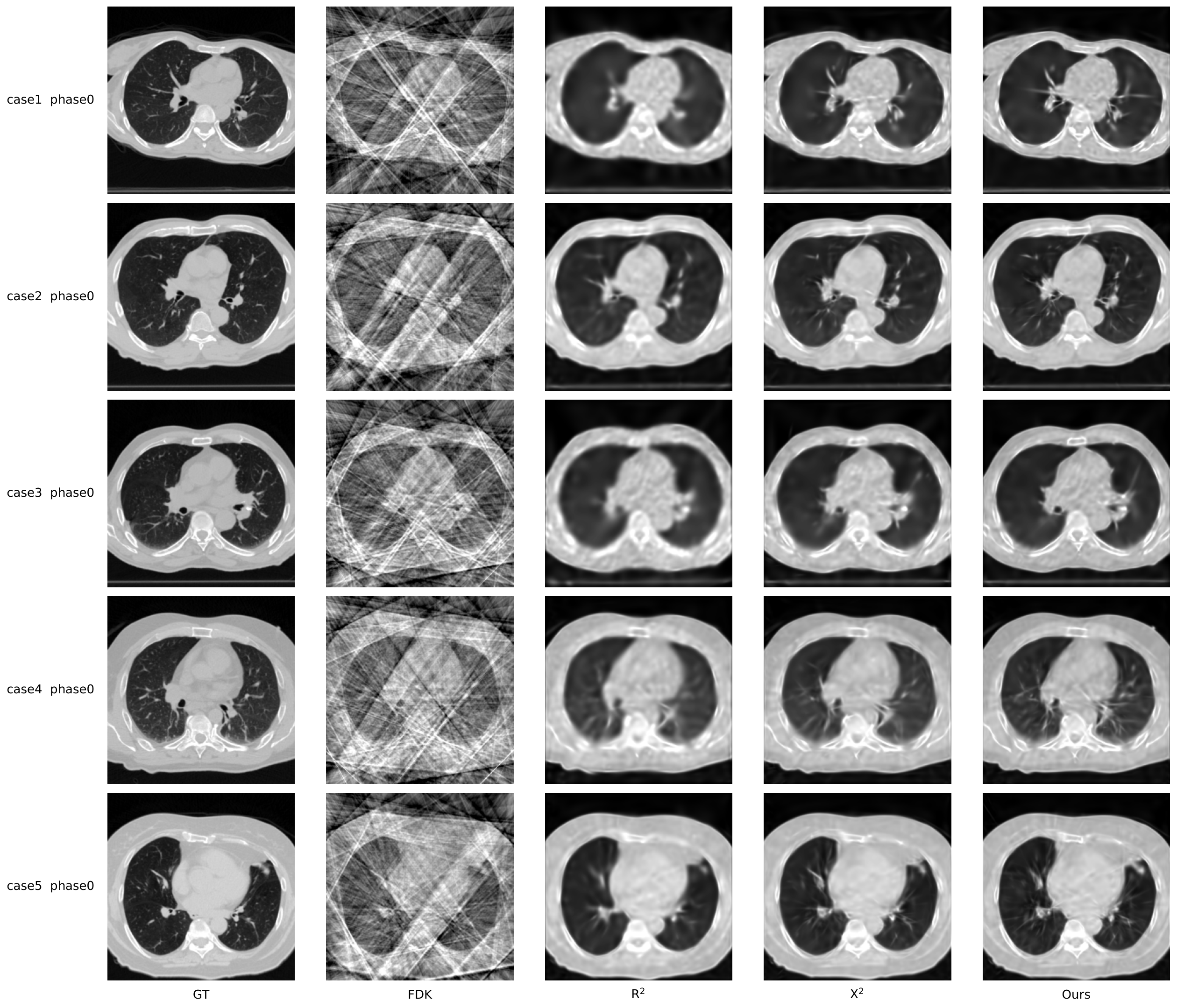}
\caption{DIR qualitative comparison (axial view) across case1--5 at phase $0$.}
\label{fig:qual_dir_axial_cases}
\end{figure*}

\begin{figure*}[t]
\centering
\includegraphics[width=0.9\textwidth]{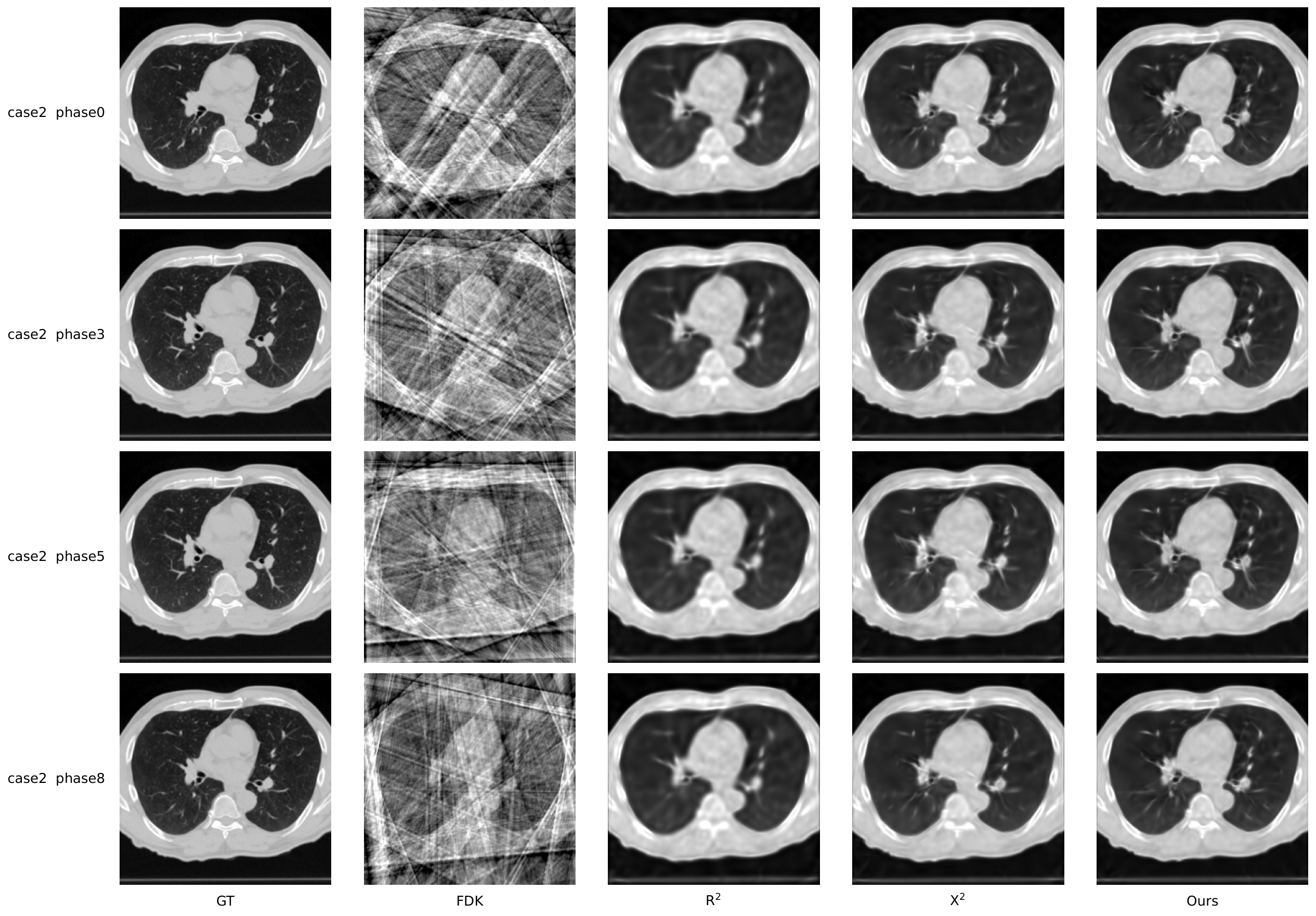}
\caption{DIR qualitative comparison (axial view) across multiple phases of case2.}
\label{fig:qual_dir_axial_phases}
\end{figure*}

\begin{figure*}[t]
\centering
\includegraphics[width=0.9\textwidth]{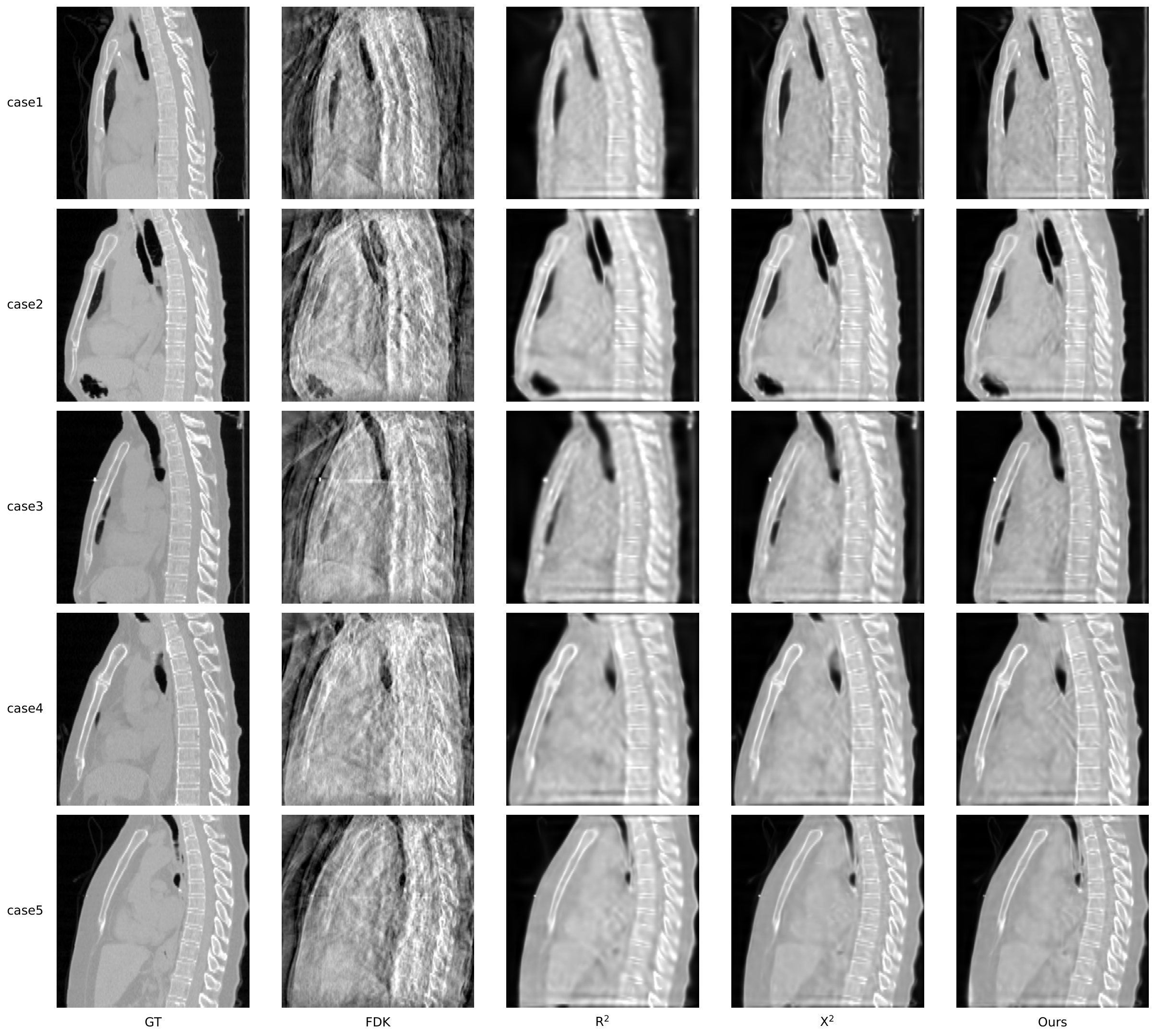}
\caption{DIR qualitative comparison (coronal view) across case1--5 at phase $0$.}
\label{fig:qual_dir_coronal}
\end{figure*}

\begin{figure*}[t]
\centering
\includegraphics[width=0.9\textwidth]{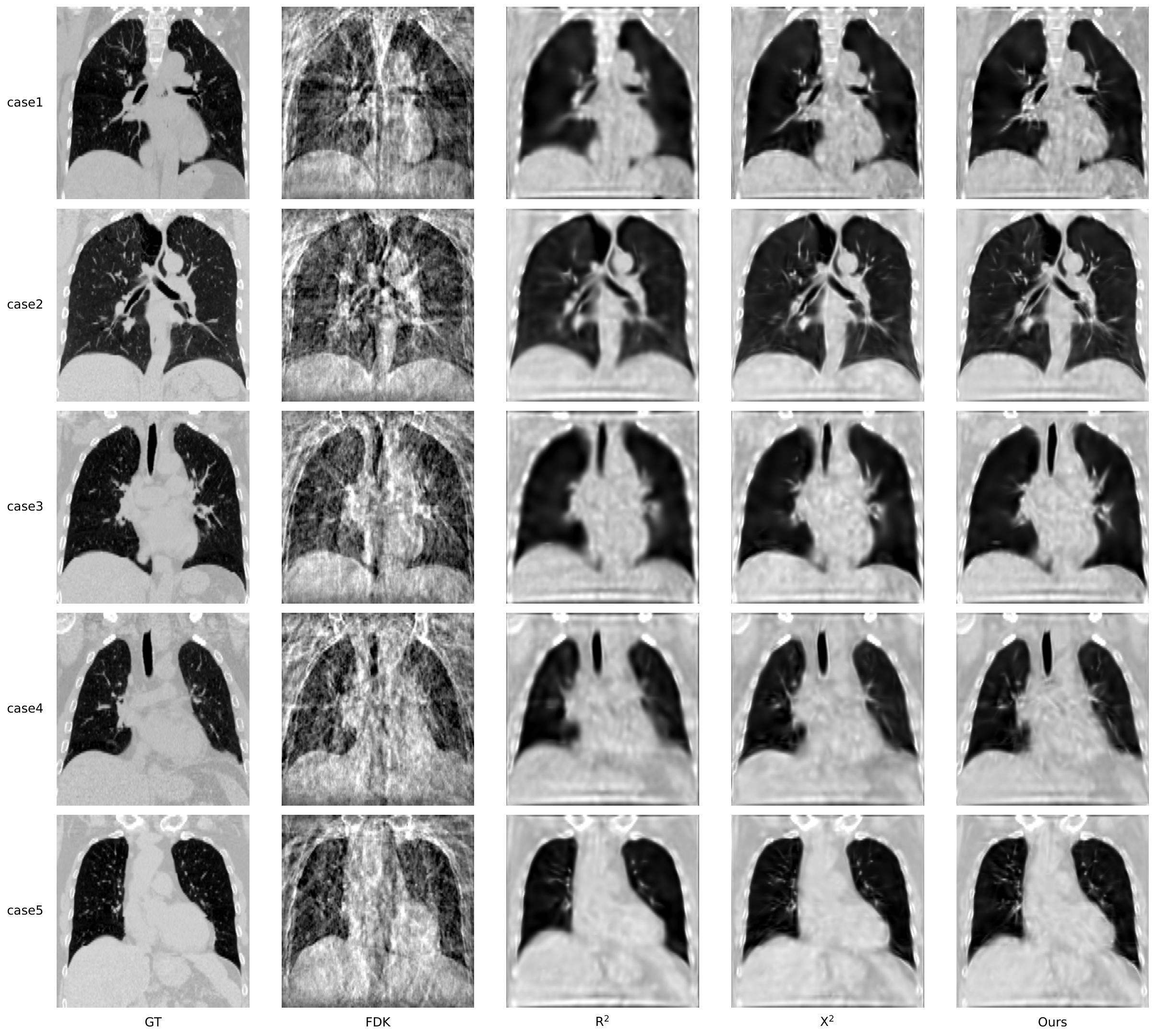}
\caption{DIR qualitative comparison (sagittal view) across case1--5 at phase $0$.}
\label{fig:qual_dir_sagittal}
\end{figure*}

We visualize representative slices for DIR case1--5 (phase $0$) and multiple phases of DIR case2 in Figures~\ref{fig:qual_dir_axial_cases}, \ref{fig:qual_dir_axial_phases}, \ref{fig:qual_dir_coronal}, and \ref{fig:qual_dir_sagittal}.
Each panel compares GT, FDK~\citep{feldkamp1984practical}, R$^{2}$-GS~\citep{zha2024r2gaussian}, X$^{2}$-GS~\citep{yu2025x2gaussian}, and Ours. Slices have undergone contrast and brightness enhancement processing.

\subsection{Per-case temporal consistency on DIR}
Table~\ref{tab:temporal_metrics_dir_cases_l1} and Table~\ref{tab:temporal_metrics_dir_cases_ssim} report Temporal-L1 and Temporal-SSIM per patient on DIR (150 views).
Since these temporal metrics primarily reflect temporal smoothness, values that are much closer to the static bound may indicate over-smoothing.
Therefore, we report them alongside fidelity metrics in the main text to distinguish genuine temporal coherence from static collapse.

\begin{table*}[t]
\centering
\small
\begingroup
\setlength{\tabcolsep}{4pt}
\renewcommand{\arraystretch}{0.95}
\begin{tabular}{lcccccc}
\toprule
Temporal-L1 $\downarrow$ & Patient1 & Patient2 & Patient3 & Patient4 & Patient5 & Average \\
\midrule
X$^{2}$-GS~\citep{yu2025x2gaussian} & 0.0038 & 0.0074 & 0.0066 & 0.0036 & 0.0029 & 0.0049 \\
\addlinespace[0.2em]
\rowcolor{gray!15} \textbf{Ours} & \textbf{0.0033} & \textbf{0.0054} & \textbf{0.0054} & \textbf{0.0043} & \textbf{0.0020} & \textbf{0.0041} \\
\bottomrule
\end{tabular}
\endgroup
\caption{Per-case Temporal-L1 on DIR (150 views). Lower is better.}
\label{tab:temporal_metrics_dir_cases_l1}
\end{table*}

\begin{table*}[t]
\centering
\small
\begingroup
\setlength{\tabcolsep}{4pt}
\renewcommand{\arraystretch}{0.95}
\begin{tabular}{lcccccc}
\toprule
Temporal-SSIM $\uparrow$ & Patient1 & Patient2 & Patient3 & Patient4 & Patient5 & Average \\
\midrule
X$^{2}$-GS~\citep{yu2025x2gaussian} & 0.9914 & 0.9834 & 0.9831 & 0.9955 & 0.9909 & 0.9889 \\
\addlinespace[0.2em]
\rowcolor{gray!15} \textbf{Ours} & \textbf{0.9937} & \textbf{0.9920} & \textbf{0.9897} & \textbf{0.9926} & \textbf{0.9925} & \textbf{0.9921} \\
\bottomrule
\end{tabular}
\endgroup
\caption{Per-case Temporal-SSIM on DIR (150 views). Higher is better.}
\label{tab:temporal_metrics_dir_cases_ssim}
\end{table*}

\subsection{Per-case Quantitative Results}
\paragraph{SPARE breakdown.}
Table~\ref{tab:spare_main} reports SPARE results per case under $300/150/60$ views; the first block corresponds to $300$ views.
The gains over X$^{2}$-GS are consistent across cases and view budgets, mirroring the averaged SPARE numbers in Table~\mainTableCrossDataset.
The FDK rows provide an analytic reconstruction reference under each independently normalized acquisition setting; the learned-method comparisons constitute the primary cross-budget evaluation.

\begin{table*}[t]
\centering
\small
\begingroup

\renewcommand{\arraystretch}{0.92}
\setlength{\tabcolsep}{1mm}
\begin{tabular}{lcccccccc}
\toprule
\multirow{2}{*}{Method} & \multicolumn{2}{c}{Patient1} & \multicolumn{2}{c}{Patient2} & \multicolumn{2}{c}{Patient3} & \multicolumn{2}{c}{Average} \\
\cmidrule(lr){2-3} \cmidrule(lr){4-5} \cmidrule(lr){6-7} \cmidrule(lr){8-9}
& PSNR & SSIM & PSNR & SSIM & PSNR & SSIM & PSNR & SSIM \\
\midrule
\multicolumn{9}{c}{\textit{300 views (100\%)}} \\
\addlinespace[0.2em]
FDK~\citep{feldkamp1984practical} & \tabnum{9.85} & \tabnum{0.232} & \tabnum{11.85} & \tabnum{0.229} & \tabnum{21.04} & \tabnum{0.616} & \tabnum{14.25} & \tabnum{0.359} \\
NAF~\citep{zha2022naf} & \tabnum{28.67} & \tabnum{0.908} & \tabnum{29.25} & \tabnum{0.880} & \tabnum{27.39} & \tabnum{0.892} & \tabnum{28.44} & \tabnum{0.893} \\
X-GS~\citep{cai2024xgaussian} & \tabnum{14.16} & \tabnum{0.328} & \tabnum{17.37} & \tabnum{0.356} & \tabnum{23.06} & \tabnum{0.652} & \tabnum{18.20} & \tabnum{0.442} \\
R$^{2}$-GS~\citep{zha2024r2gaussian} & \tabnum{30.04} & \tabnum{0.907} & \tabnum{32.06} & \tabnum{0.901} & \tabnum{31.26} & \tabnum{0.916} & \tabnum{31.12} & \tabnum{0.908} \\
X$^{2}$-GS~\citep{yu2025x2gaussian} & \tabnumU{31.38} & \tabnumU{0.920} & \tabnumU{32.47} & \tabnumU{0.907} & \tabnumU{32.87} & \tabnumU{0.939} & \tabnumU{32.24} & \tabnumU{0.922} \\
\addlinespace[0.2em]
\rowcolor{gray!15} \textbf{Ours} & \tabnumB{32.47} & \tabnumB{0.928} & \tabnumB{34.17} & \tabnumB{0.921} & \tabnumB{33.95} & \tabnumB{0.942} & \tabnumB{33.53} & \tabnumB{0.930} \\
\addlinespace[0.2em]
\multicolumn{9}{c}{\textit{150 views (50\%)}} \\
\addlinespace[0.2em]
FDK~\citep{feldkamp1984practical} & \tabnum{17.65} & \tabnum{0.591} & \tabnum{21.86} & \tabnum{0.586} & \tabnum{20.66} & \tabnum{0.595} & \tabnum{20.06} & \tabnum{0.591} \\
R$^{2}$-GS~\citep{zha2024r2gaussian} & \tabnum{27.87} & \tabnum{0.876} & \tabnum{30.22} & \tabnum{0.884} & \tabnum{29.04} & \tabnum{0.892} & \tabnum{29.04} & \tabnum{0.884} \\
X$^{2}$-GS~\citep{yu2025x2gaussian} & \tabnumU{30.15} & \tabnumU{0.912} & \tabnumU{30.69} & \tabnumU{0.905} & \tabnumU{31.59} & \tabnumU{0.923} & \tabnumU{30.81} & \tabnumU{0.913} \\
\addlinespace[0.2em]
\rowcolor{gray!15} \textbf{Ours} & \tabnumB{31.50} & \tabnumB{0.924} & \tabnumB{33.00} & \tabnumB{0.923} & \tabnumB{32.55} & \tabnumB{0.929} & \tabnumB{32.35} & \tabnumB{0.925} \\
\addlinespace[0.3em]
\multicolumn{9}{c}{\textit{60 views (20\%)}} \\
\addlinespace[0.2em]
FDK~\citep{feldkamp1984practical} & \tabnum{17.06} & \tabnum{0.580} & \tabnum{20.47} & \tabnum{0.558} & \tabnum{19.54} & \tabnum{0.572} & \tabnum{19.02} & \tabnum{0.570} \\
R$^{2}$-GS~\citep{zha2024r2gaussian} & \tabnum{27.27} & \tabnum{0.851} & \tabnum{29.36} & \tabnum{0.860} & \tabnum{28.04} & \tabnum{0.860} & \tabnum{28.22} & \tabnum{0.857} \\
X$^{2}$-GS~\citep{yu2025x2gaussian} & \tabnumU{28.89} & \tabnumU{0.879} & \tabnumU{30.12} & \tabnumU{0.879} & \tabnumU{29.98} & \tabnumU{0.891} & \tabnumU{29.66} & \tabnumU{0.883} \\
\addlinespace[0.2em]
\rowcolor{gray!15} \textbf{Ours} & \tabnumB{29.70} & \tabnumB{0.884} & \tabnumB{31.33} & \tabnumB{0.891} & \tabnumB{30.21} & \tabnumB{0.888} & \tabnumB{30.42} & \tabnumB{0.887} \\
\bottomrule
\end{tabular}
\endgroup
\caption{Quantitative comparison on SPARE across three cases under sparse-view acquisition. We report 3D PSNR/SSIM averaged over time.}
\label{tab:spare_main}
\end{table*}

\paragraph{TCIA-4D-Lung breakdown.}
Table~\ref{tab:appendix_tcia_cases} provides per-case results on TCIA-4D-Lung.
Across cases, \method\ delivers the strongest average PSNR/SSIM, indicating that the improvements in Table~\mainTableCrossDataset{} are not driven by a single outlier scan.

\begin{table*}[t]
\centering
\small
\setlength{\tabcolsep}{1mm}
\begin{tabular}{lcccccccccc}
\toprule
\multirow{2}{*}{Method} & \multicolumn{2}{c}{TCIA-Case1} & \multicolumn{2}{c}{TCIA-Case2} & \multicolumn{2}{c}{TCIA-Case3} & \multicolumn{2}{c}{TCIA-Case4} & \multicolumn{2}{c}{TCIA-Average} \\
\cmidrule(lr){2-3} \cmidrule(lr){4-5} \cmidrule(lr){6-7} \cmidrule(lr){8-9} \cmidrule(lr){10-11}
& PSNR & SSIM & PSNR & SSIM & PSNR & SSIM & PSNR & SSIM & PSNR & SSIM \\
\midrule
FDK~\citep{feldkamp1984practical} & \tabnum{25.97} & \tabnum{0.545} & \tabnum{27.17} & \tabnum{0.564} & \tabnum{26.66} & \tabnum{0.524} & \tabnum{25.72} & \tabnum{0.531} & \tabnum{26.38} & \tabnum{0.541} \\
R$^{2}$-GS~\citep{zha2024r2gaussian} & \tabnumB{33.66} & \tabnumU{0.902} & \tabnumU{35.20} & \tabnum{0.918} & \tabnumU{35.45} & \tabnum{0.919} & \tabnumU{34.70} & \tabnum{0.907} & \tabnumU{34.75} & \tabnum{0.912} \\
X$^{2}$-GS~\citep{yu2025x2gaussian} & \tabnum{32.51} & \tabnum{0.896} & \tabnum{34.84} & \tabnumU{0.921} & \tabnum{35.22} & \tabnumU{0.924} & \tabnum{34.48} & \tabnumU{0.914} & \tabnum{34.26} & \tabnumU{0.914} \\
\addlinespace[0.2em]
\rowcolor{gray!15} \textbf{Ours} & \tabnumU{33.27} & \tabnumB{0.908} & \tabnumB{35.72} & \tabnumB{0.931} & \tabnumB{35.86} & \tabnumB{0.932} & \tabnumB{35.20} & \tabnumB{0.923} & \tabnumB{35.01} & \tabnumB{0.924} \\
\bottomrule
\end{tabular}
\caption{Per-case results on TCIA-4D-Lung (TCIA-Case1--4). We report 3D PSNR/SSIM averaged over time for each case and their mean.}
\label{tab:appendix_tcia_cases}
\end{table*}

\end{document}